\documentclass[11pt]{article}
\usepackage[top=1in, bottom=1in, left=1in, right=1in]{geometry} 
\usepackage{setspace} 
\usepackage{graphicx} 

\usepackage{comment}
\usepackage[medium]{titlesec}
\usepackage{todonotes}
\usepackage{empheq}
\usepackage[showdeletions]{color-edits}
\addauthor[Nina]{nb}{red}
\addauthor[Weina]{ww}{purple}
\usepackage{natbib}

\newcommand{\degree}{\kappa}

\newcommand{\loss}{\ell}

\newcommand{\tsam}{X^{\mathsf{tr}}}

\usepackage[utf8]{inputenc} 
\usepackage[T1]{fontenc}    
\usepackage{hyperref}       

\usepackage{url}            
\usepackage{booktabs}       
\usepackage{amsfonts}       
\usepackage{nicefrac}       
\usepackage{microtype}      
\usepackage{xcolor}         
\usepackage{amsmath,amsthm,amssymb}
\usepackage{cleveref}
\usepackage{enumitem}
\usepackage{bigints}
\usepackage{dsfont}
\usepackage{bm}
\allowdisplaybreaks

\usepackage{xparse}
\renewcommand{\P}[1]{\mathbb{P}\left(#1\right)} 
\NewDocumentCommand{\E}{o m}{%
  \ensuremath
  {\mathbb{E}%
  \IfValueT{#1}{_{#1}}%
  \!\left[#2\right]}
}
\newcommand{\given}{\;\middle|\;} 

\newcommand{\Uniform}{\mathrm{Uniform}}

\newcommand{\R}{\mathbb{R}}

\newcommand{\Z}{\mathbb{Z}}
\newcommand{\HH}{\mathcal{H}}
\newcommand{\argmin}{\mathop{\mathrm{argmin}}}

\newtheorem{theorem}{Theorem}
\newtheorem{lemma}[theorem]{Lemma}

\newtheorem{corollary}[theorem]{Corollary}
\newtheorem{definition}[theorem]{Definition}

\title{Noise Schedule Tuning for Flow Matching}
\date{}
\author{Maria-Florina Balcan \\ Carnegie Mellon University \\ \texttt{ninamf@cs.cmu.edu} \\
\and Nicholas M. Boffi \\ Carnegie Mellon University  \\
\texttt{nboffi@andrew.cmu.edu}\\
\and Andreas Kalavas \\ Carnegie Mellon University  \\ \texttt{akalavas@cs.cmu.edu} \\
\and Weina Wang \\ Carnegie Mellon University \\ \texttt{weinaw@cs.cmu.edu} \\
}

\begin{document}

\maketitle

\begin{abstract}
Flow matching is a major framework for generative modeling in AI, where the goal is to generate new data samples from the same distribution as training data.
At a high level, flow matching generates data by transforming a Gaussian distribution into the data distribution through an ordinary differential equation (ODE).
A key design choice is the \emph{noise schedule}, which specifies the path of this transformation, and has a significant effect on performance.
While there has been a growing body of work recently on how the noise schedule affects the error incurred by the numerical solver of the ODE, much less is understood about its interaction with training.

In this paper, we study an emerging training approach for flow matching that we call \emph{train and tune}.
Under this approach, one first trains a model without committing to a particular noise schedule, and then uses separate tuning data to select a schedule on which the trained model performs well.
We propose the first theoretical formulation of this tuning procedure as a statistical learning problem, which allows us to isolate the statistical complexity of noise schedule tuning from other sources of complexity in the flow matching pipeline.
We focus on the following fundamental question: \emph{how much tuning data is needed to learn a near-optimal noise schedule?}
Our main result gives an upper bound on this sample complexity, establishing a first statistical foundation for noise schedule tuning.
Our analysis brings together tools from reproducing kernel Hilbert space analysis, algebraic geometry, and statistical learning theory.

\end{abstract}

\section{Introduction}

Flow matching \cite{DBLP:journals/jmlr/AlbergoBV25,lipman2023flow,liu2022flow,Tong2023ImprovingAG}, closely related to diffusion models \cite{ho2020denoising,song2020denoising,song2021scorebasedgenerativemodelingstochastic}, is a major framework for generative modeling in modern AI, where the goal is to learn an unknown data distribution from observed training data samples and then generate new samples from the same distribution.
At a high level, flow matching generates data by transforming a Gaussian distribution, often referred to as noise, into the data distribution through an ordinary differential equation (ODE). 
Unlike classical sampling problems (see, e.g., \cite{https://doi.org/10.1002/rsa.20135}), where the target distribution is known, here the target distribution is unknown, and thus the transformation itself must be learned from data through training.

A key design choice in flow matching is the \emph{noise schedule}, which has a significant effect on performance in practice \cite{chen2023importancenoiseschedulingdiffusion,ho2020denoising,jabri2023scalableadaptivecomputationiterative,nichol2021improveddenoisingdiffusionprobabilistic,von-platen-etal-2022-diffusers,xu2022geodiff}.
To better see the role of the noise schedule, here we first briefly describe the mathematical formulation of flow matching.
Let $X\sim p_*$ denote a data sample and let $Z\sim N(0,I)$ be independent Gaussian noise.
Flow matching considers the interpolation process $I_t=\alpha_t Z+\beta_t X,t\in[0,1]$, where $(\alpha_0,\beta_0)=(1,0)$ and $(\alpha_1,\beta_1)=(0,1)$, so that the interpolation moves from Gaussian noise to the data distribution.
The pair of curves $(\alpha_t,\beta_t)_{t\in[0,1]}$ is called the \emph{noise schedule}, which specifies the path of this transformation.
Flow matching performs sampling, i.e., generates new data samples, by solving an ODE associated with this interpolation process.
The drift of this ODE can be expressed in terms of the conditional expectation $m(\alpha,\beta,y)=\mathbb{E}\left[X\mid \alpha Z+\beta X=y\right]$, named the denoiser.
Because the data distribution $p_*$ is unknown, the form of this function is also unknown and must be learned from training data. 
Sampling is then performed by replacing the true denoiser with the learned denoiser in the drift of the ODE and solving the resulting ODE numerically.

The noise schedule affects the performance of flow matching through the following two sources of error.
One source of error comes from numerically solving the ODE, referred to as the sampling error.
There has recently been a growing body of work on designing noise schedules to control this sampling error \cite{benton2024nearly,blockGenerativeModelingDenoising2022,chen2026highaccuracy,hchen_improved_score,chen2022sampling,conforti2024klconvergenceguaranteesscore,KonWanSri_26}.
Another source of error is the training process that learns the form of the denoiser.
In particular, the learned denoiser can have different levels of accuracy at different noise levels, and the noise schedule determines which parts of the learned denoiser are used during sampling. 
Compared with its effect on numerical sampling error, this interaction between the noise schedule and training is much less understood. 
This is the focus of our work.

We study an emerging training approach \cite{abuduweili2025enhancing,3692070.3693820,zhang2026optimizesamplingtuneddiffusion}, adapted from \cite{karrasElucidatingDesignSpace2022}, that we call \emph{train and tune}. 
In the first stage, one trains the denoiser over a range of noise levels without committing to a particular noise schedule. 
In the second stage, one uses a separate set of \emph{tuning data} to select a schedule on which the trained denoiser performs well. 
Because different schedules can be evaluated without retraining the denoiser, this approach separates noise schedule selection from the more computationally expensive training stage.

\paragraph{Sample complexity question for noise schedule tuning.}
Our first contribution is to formulate this tuning procedure as a statistical learning problem.
Once we obtain the learned denoiser $\widehat m^*$ from the first stage, each feasible noise schedule $(\alpha_t,\beta_t)$ induces a loss function $\loss_{(\alpha_t,\beta_t)}(\cdot)$ whose input is a data sample.
This loss function is obtained by integrating the error of the learned denoiser along that schedule.
The ideal schedule minimizes the expected loss $\E[X\sim p_*]{\loss_{(\alpha_t,\beta_t)}(X)}$, whereas in practice the schedule is selected by minimizing the empirical loss over the tuning data. 
It then leads to the following fundamental question:
\emph{how much tuning data is needed to learn a near-optimal noise schedule?}
This formulation allows us to isolate the statistical complexity of noise schedule tuning from other sources of complexity in the flow matching pipeline, such as learning the denoiser itself and numerically solving the sampling ODE.

\paragraph{Main results.}
To study this question, we consider the setting where the denoiser $\widehat m^*$ is learned over a vector-valued reproducing kernel Hilbert space (RKHS).
Unlike in standard kernel regression, the training loss here involves averaging over noise levels and Gaussian noise even for a fixed set of training data.
We establish a modified representer theorem (Theorem~\ref{thm:representer}) for this setting, which expresses the learned denoiser in terms of averages of kernel evaluations.
This representation allows us to characterize how the tuning loss depends on the noise schedule through the underlying kernel and forms the basis of our sample complexity analysis.

Our main results are sample complexity bounds for learning a near-optimal noise schedule.
We study polynomial noise schedules, where $\alpha_t$ and $\beta_t$ are polynomial functions of time $t$ of degree at most $\degree$.
We first establish a general sample complexity bound (Theorem~\ref{thm:gen-theorem}) in terms of the pseudo-dimension of a family of auxiliary function classes that capture how the kernel terms in the tuning loss vary with the noise schedule.
When the pseudo-dimensions of these function classes are uniformly bounded by $\Delta$, we show that
$n=O\bigl(\frac{H^2}{\epsilon^2}\left(\Delta +\log \frac{1}{\delta}\right)\bigr)$
tuning samples are sufficient to learn a noise schedule whose expected loss is within $\epsilon$ of the optimal expected loss with probability at least $1-\delta$, where $H$ is an upper bound on the tuning loss.
Notably, this bound has no explicit dependence on the ambient data dimension.

We then instantiate our general result for two widely used kernels: the Gaussian kernels and the Laplacian kernels.
For both kernels, we prove that the pseudo-dimensions of the associated function classes are uniformly bounded as $O(\degree^2)$ (Lemma~\ref{lem:ker-pseudo}).
This yields a sample complexity bound of
$n=O\bigl(\frac{H^2}{\epsilon^2}\left(\degree^2 +\log \frac{1}{\delta}\right)\bigr)$ (Corollary~\ref{cor:gl-instant}).
Thus, for these kernels, the dependence of the sample complexity on the degree of the polynomial noise schedules is at most quadratic, with no explicit dependence on the ambient data dimension.

\paragraph{Proof techniques.}
Our proofs bring together several tools that do not usually appear together. 
To establish the modified representer theorem, we take a functional analysis approach, introducing linear operators from the RKHS to an $L^2$ space and characterizing their adjoint operators.
We then use the Lax--Milgram theorem to establish the existence and uniqueness of the learned denoiser and derive its representation.

A key challenge in the subsequent sample complexity analysis is that the tuning loss involves multiple expectations and an integral over time, making it difficult to directly bound the pseudo-dimension of the loss function class.
Instead, using the modified representer theorem, we express the loss function as an average of simpler functions, which form a family of auxiliary function classes.
We relate the covering numbers of the function classes before and after averaging by exploiting the fact that averaging is a contraction under appropriately chosen $L^2$ distances.
This allows us to use Dudley's entropy integral to bound the empirical Rademacher complexity of the loss function class in terms of the pseudo-dimensions of the simpler function classes.

To bound the pseudo-dimensions of these simpler function classes for Gaussian and Laplacian kernels, we use the Pfaffian GJ framework \cite {balcan2025algorithmconfigurationstructuredpfaffian}.
An important observation is that, at any fixed time $t$, the squared distances appearing in the kernel evaluations are quadratic polynomials in the coefficients of the polynomial noise schedules, regardless of the ambient data dimension.
By further exploiting the structure of the loss, we construct Pfaffian chains whose lengths and degrees are bounded by constants independent of both $\degree$ and the ambient data dimension.
Since the number of parameters of a polynomial noise schedule is linear in $\degree$, this leads to a pseudo-dimension bound of $O(\degree^2)$ with no dependence on the ambient data dimension.

\paragraph{Additional Related Work.} The GJ framework \cite{classicGJ} and its extension, the Pfaffian GJ framework \cite {balcan2025algorithmconfigurationstructuredpfaffian}, have recently been used in the context of data-driven algorithm design \cite{Balcan_2021} for analyzing the learnability of hyperparameters for regression problems \cite{NEURIPS2023_fd62b656}, learning in a data-driven way algorithms for building decision trees \cite{balcan2025algorithmconfigurationstructuredpfaffian,pmlr-v244-balcan24a}, as well for data-driven algorithms for numerical linear algebra \cite{pmlr-v178-bartlett22a}.

\paragraph{Basic Notation.}
Let $\R,\R_{\ge 0},\R_+$ denote real numbers, nonnegative reals, and positive reals, respectively; similarly, let $\Z,\Z_{\ge 0},\Z_+$ denote integers, nonnegative integers, and positive integers, respectively.
Let $[n]=\{1,2,\dots,n\}$ for any positive integer $n$.
We use $\log$ to denote the natural logarithm by default.
Polynomials considered in this paper are all real polynomials.
We use $\deg(P)$ to denote the degree of a polynomial $P$.
The inner product $\langle \cdot,\cdot\rangle$ and norm $\|\cdot\|$ without subscripts are the Euclidean inner product and norm, respectively.
The sign function is defined as $\mathsf{sign}(a)=1$ if $a\ge 0$ and $\mathsf{sign}(a)=0$ otherwise. Moreover, we use the convention that $0/0=1$.

\paragraph{Organization.} 
We begin by stating the formal setup of our problem in \Cref{sec:setup} and presenting our main results, which consist of \Cref{thm:representer}, \Cref{thm:gen-theorem}, and the instantiations for Gaussian and Laplacian kernels, in \Cref{sec:main-results}. Then, we provide the proof of \Cref{thm:representer} in \Cref{sec:proof-representer-d-1}, and the proof of \Cref{thm:gen-theorem} and the instantiations for Gaussian and Laplacian kernels in \Cref{sec:sample-compl}. Finally, we make an AI disclosure in \Cref{sec:aidis}.

\section{Problem Setup}\label{sec:setup}

\subsection{Background on Flow Matching}
Flow matching is a method for generating samples from an unknown probability distribution given only data samples from that distribution.
Consider a target distribution on $\mathbb{R}^d$ with density $p_*$, which we refer to as the \emph{data distribution}, and let $X\sim p_*$.
We further assume that the support of $p_*$ is within the ball $\{x\in\mathbb{R}^d\colon \|x\|\le R\}$.
The starting point is the interpolation process $(I_t\colon t\in[0,1])$ defined by
\begin{equation*}
I_t = \alpha_t Z + \beta_t X,\quad t\in[0,1],
\end{equation*}
where $Z\sim N(0,I_d)$,
the standard Gaussian distribution on $\R^d$, and $Z$ is independent from $X$.
We often refer to $Z$ as the \emph{noise}.
The deterministic coefficients $\alpha_t$ and $\beta_t$ satisfy
$(\alpha_0,\beta_0)=(1,0)$ and $(\alpha_1,\beta_1)=(0,1)$.
Thus, $I_0=Z$ is pure noise, while $I_1=X$ follows the data distribution.
We refer to $(\alpha_t,\beta_t)_{t\in[0,1]}$, or sometimes simply $(\alpha_t,\beta_t)$, as the \emph{noise schedule}.

The process $(I_t\colon t\in[0,1])$ itself cannot be used to generate new data samples, since its definition already involves a data sample $X$.
The key observation underlying flow matching is that the distribution of $I_t$ can be generated by an ordinary differential equation (ODE).
In particular, let $(X_t\colon t\in[0,1])$ be a solution to the following ODE:
\begin{equation*}\label{eq:sim-ode}
\dot X_t = \frac{\dot \alpha_t}{\alpha_t}X_t + \left(\dot\beta_t-\frac{\dot \alpha_t \beta_t}{\alpha_t}\right) m(t,X_t), \quad t\in[0,1], \qquad X_0\sim N(0,I_d),
\end{equation*}
where
\begin{equation}\label{eq:denoiser-fixed-schedule}
    m(t,y)=\E{X\given \alpha_t Z+\beta_t X = y},\quad \forall t\in[0,1],\ y\in\R^d.
\end{equation}
Then at every $t\in[0,1]$, the state $X_t$ has the same distribution as $I_t$.
Consequently, starting from Gaussian noise and solving this ODE transports the distribution from $N(0,I_d)$ to the data distribution, so that $X_1$ is a sample from $p_*$.
However, the difficulty is that the function $m(t,\cdot)$ depends on the unknown data distribution.
Flow matching therefore learns this function from data and uses the learned function in the ODE for sampling.

\subsection{Train-and-Tune Approach and Its Statistical Learning Formulation}
A classical approach for training a flow matching model is to first fix a noise schedule $(\alpha_t,\beta_t)$ and then learn the corresponding function $m(t,\cdot)$ from training data.
In this paper, we focus instead on a new emerging two-stage training approach, which we refer to as \emph{train and tune}. 
In the first stage, one learns a denoiser from training data without committing to a particular schedule.
This denoiser generalizes the function $m(t,\cdot)$ by allowing a range of noise levels, rather than only those specified by a predetermined noise schedule.
In the second stage, one uses a separate set of \emph{tuning data} to select the noise schedule.
This approach separates noise schedule selection from the more computationally expensive first step, allowing greater flexibility in how the schedule is selected downstream.
Below, we formalize this train-and-tune procedure and introduce a statistical learning formulation of the noise schedule tuning problem.

\paragraph{Denoiser training.}
In this train-and-tune approach, the \emph{denoiser} is a function defined as follows
\begin{equation}\label{eq:denoiser-general}
m(\alpha,\beta,y) = \E{X \given \alpha Z+\beta X=y},\quad \forall (\alpha,\beta,y)\in[0,1]^2\times \R^d.
\end{equation}
Unlike the denoiser $m(t,\cdot)$ in \eqref{eq:denoiser-fixed-schedule} for the classical approach, which is tied to a predetermined noise schedule, the denoiser $m(\alpha,\beta,\cdot)$ here is defined for any noise level specified by $(\alpha,\beta)$.

During the denoiser training stage, we are given $M$ training data samples $\tsam_1,\tsam_2,\dots,\tsam_M$.
In addition, we can generate samples of $(\alpha,\beta)$ from the uniform distribution $\mu$ on $[0,1]^2$ and samples of the noise $Z$ from the standard Gaussian distribution $N(0,I_d)$ as needed.
We therefore model the denoiser training as minimizing the loss
\begin{equation*}\label{eq:loss}
    L_{M}(\widehat{m}) =
    \frac{1}{M}\sum_{i=1}^M
    \mathbb{E}_{\substack{(\alpha,\beta)\sim\mu\\ Z\sim N(0,I_d)}}
    \Bigl[\bigl\|\widehat m(\alpha,\beta,\alpha Z + \beta \tsam_i) - \tsam_i\bigr\|^2\Bigr],
\end{equation*}
where $\|\cdot \|$ denotes the Euclidean norm.
This loss has both an empirical average over the finite set of training samples and a population average over the randomness in $\alpha,\beta$ and noise $Z$.
This formulation captures the finite availability of training data while treating $\alpha,\beta$ and $Z$ as freely generated.
Later, we consider a regularized version of this loss.

\paragraph{Noise schedule tuning.}
After the first stage, we obtain a learned denoiser $\widehat{m}^*$.
The second stage uses tuning data to select a noise schedule.
To formulate an objective for this tuning problem, we consider how a candidate noise schedule affects the sampling ODE and the resulting output distribution.
Given a noise schedule $(\alpha_t,\beta_t)$, new data samples will be generated by solving the ODE
\[
\dot X_t = \frac{\dot \alpha_t}{\alpha_t}X_t + \left(\dot\beta_t-\frac{\dot \alpha_t \beta_t}{\alpha_t}\right) \widehat{m}^*(\alpha_t,\beta_t,X_t), \quad t\in[0,1], \quad X_0\sim N(0,I_d).
\]
In practice, the ODE is often stopped at some $T<1$, a technique known as \emph{early stopping}, which we also adopt.
Existing work has shown that the error in the output distribution can be controlled in terms of $\E[X\sim p_*]{\loss_{(\alpha_t,\beta_t)}(X)}$ \cite{benton2024error,lipman2023flow}, where the loss function $\loss_{(\alpha_t,\beta_t)}(\cdot)$ is defined as
\begin{align}
\loss_{(\alpha_t,\beta_t)}(x)=\int_0^T \left(\dot\beta_t-\frac{\dot \alpha_t \beta_t}{\alpha_t}\right)^2\E[Z\sim N(0,I_d)]{\left\|\widehat{m}^*(\alpha_t,\beta_t,\alpha_tZ+\beta_t x)-x\right\|^2}dt.
\label{eq:loss-noise-opt}
\end{align}
We therefore formulate noise schedule tuning as the statistical learning problem of selecting a noise schedule that minimizes the population tuning loss $\E[X\sim p_*]{\loss_{(\alpha_t,\beta_t)}(X)}$.
Given tuning data samples $X_i^{\mathsf{tun}}$, $i=1,2,\dots,n$, drawn from $p_*$, we approximate this objective by minimizing the empirical tuning loss
\[
\frac{1}{n}\sum_{i=1}^n \loss_{(\alpha_t,\beta_t)}(X_i^{\mathsf{tun}})=\frac{1}{n}\sum_{i=1}^n \int_0^T \left(\dot\beta_t-\frac{\dot \alpha_t \beta_t}{\alpha_t}\right)^2\E[Z\sim N(0,I_d)]{\left\|\widehat{m}^*(\alpha_t,\beta_t,\alpha_tZ+\beta_t X_i^{\mathsf{tun}})-X_i^{\mathsf{tun}}\right\|^2}dt.
\]

\subsection{Fundamental Question}
Our statistical learning formulation of noise schedule tuning leads to a natural sample complexity question: how much tuning data is needed to reliably select a good noise schedule?
More precisely, we ask the following question.

\par
\medskip
\noindent
\emph{How many tuning samples are sufficient to ensure that minimizing the empirical tuning loss also approximately minimizes the population tuning loss
$\E[X\sim p_*]{\loss_{(\alpha_t,\beta_t)}(X)}$?}
\par
\medskip

\section{Main Results}\label{sec:main-results}
We present our main results in this section.
To make the problem tractable, we assume that the learned denoiser $\widehat{m}^*$ is obtained by optimizing over a reproducing kernel Hilbert space (RKHS).
We first establish a representer theorem that characterizes $\widehat{m}^*$ in this RKHS setting.
We then provide a sample
complexity bound that depends on the pseudo-dimension of the class of integrand functions. These results are presented for general kernel functions. Subsequently, we instantiate them for two common classes of kernel functions, namely the Gaussian and the Laplacian.

\subsection{RKHS Setting and Representer Theorem}
We assume that the learned denoiser $\widehat{m}^*$ is an element of a vector-valued RKHS $\HH$ with a kernel.
Recall that a denoiser $m(\alpha,\beta,y)$, defined in \eqref{eq:denoiser-general}, is a function of the noise level specified by $(\alpha,\beta)$ and the noisy observation $y$.
Accordingly, let $\HH$ be the vector-valued RKHS associated with a
kernel function $K\colon ([0,1]^2\times\R^d)\times([0,1]^2\times\R^d)\rightarrow\R^{d\times d}$ that is symmetric, continuous and that satisfies the condition
\begin{equation}\label{eq:kernormcond}
    \E[\substack{(\alpha,\beta)\sim\mu\\ Z\sim N(0,I_d)}]
{
\left\|K\bigl((\alpha,\beta,\alpha Z+\beta x),(\alpha,\beta,\alpha Z+\beta x)\bigr)\right\|_{2}
}<\infty,\quad \forall x\in \R^d.
\end{equation}
For this RKHS $\HH$, let $\langle \cdot, \cdot \rangle_{\HH}$ and $\|\cdot\|_{\HH}$ denote the associated inner product and norm, respectively.

We assume that the learned denoiser $\widehat{m}^*$ is obtained by minimizing a regularized loss over $\HH$.
Specifically,
\begin{gather}
    \widehat m^* \in \argmin_{\widehat m \in \HH} L_{M,\lambda}(\widehat m), 
\end{gather}
for some chosen $\lambda > 0$, where the regularized loss function is defined as
\begin{equation}\label{eq:loss-regularized}
    L_{M,\lambda}(\widehat{m}) =
    \frac{1}{M}\sum_{i=1}^M
    \mathbb{E}_{\substack{(\alpha,\beta)\sim\mu\\ Z\sim N(0,I_d)}}
    \Bigl[\bigl\|\widehat m(\alpha,\beta,\alpha Z + \beta \tsam_i) - \tsam_i\bigr\|^2\Bigr]
    + \lambda \|\widehat m\|_{\HH}^2.
\end{equation}
This RKHS setting allows us to establish a more explicit characterization of $\widehat{m}^*$.
In standard empirical risk minimization, the representer theorem (see, e.g., \cite{DBLP:conf/colt/ScholkopfHS01,10.7551/mitpress/4175.001.0001})
implies that the optimizer can be expressed as a linear combination of kernel functions evaluated at training samples.
However, in our setting, the loss function involves both an empirical average over the training samples and a population average over the additional randomness in $\alpha,\beta$, and $Z$.
As a result, the classical representer theorem does not directly apply.
Below we establish a modified representer theorem for our setting.

\begin{theorem}[Modified Representer Theorem]
\label{thm:representer}
Consider the learned denoiser $\widehat{m}^*$ obtained by minimizing the regularized loss $L_{M,\lambda}$ for a $\lambda>0$ over the RKHS $\HH$.
Then $\widehat{m}^*$ can be written as follows: for any $(\alpha,\beta,y)\in [0,1]^2\times \R^d$,
\begin{equation}\label{eq:scoreform}
\widehat m^*(\alpha,\beta,y)
= \sum_{i=1}^M
\mathbb{E}_{\substack{(\alpha',\beta')\sim\mu\\ Z'\sim N(0,I_d)}}
\Bigl[
K\bigl((\alpha,\beta,y),(\alpha',\beta',\alpha' Z' + \beta' \tsam_i)\bigr)
{C_i^*}(\alpha',\beta',Z')
\Bigr],
\end{equation}
where each $C_i^*\colon [0,1]^2\times \R^d \to \R^d$, $i=1,2,\dots,M$, is a function in $L^2(\mu\otimes N(0,I_d);\R^d)$, i.e., each $C_i^*$ is a function such that the expectation $\E[\substack{(\alpha',\beta')\sim\mu\\ Z'\sim N(0,I_d)}]{\left\|C_i^*(\alpha',\beta',Z')\right\|^2}$ is well-defined and is finite.
\end{theorem}

In Theorem~\ref{thm:representer}, the representation in \eqref{eq:scoreform} can be viewed as an expected version of a linear combination of kernel functions, where the $C_i^*$s play the role of the linear coefficients.
A proof of this theorem 
is provided in Section~\ref{sec:proof-representer-d-1}.

\subsection{Sample Complexity Bound for Noise Schedule Tuning}
We now present an upper bound on the sample complexity of noise schedule tuning, i.e., minimizing the loss function \eqref{eq:loss-noise-opt} on tuning data.
To this end, we restrict attention to noise schedules that are polynomial functions of time.
Specifically, we consider the following class of noise schedules for $\degree \ge 2$
\begin{equation}
\begin{split}
\mathcal{S}_{\degree}=\biggl\{(\alpha_t,\beta_t)_{t\in[0,1]} \biggm|\;
&\text{there exist }a_h\in\R, b_h\in \R,h=0,1,\dots,\degree,\\
&\text{such that }
\alpha_t = \sum_{h=0}^{\degree} a_h t^h,\;
\beta_t = \sum_{h=0}^{\degree} b_h t^h,\;t\in[0,1],\\
&\text{\phantom{such that }} a_0=1,\; \sum_{h=0}^{\degree} a_h=0,\; b_0 = 0,\; \sum_{h=0}^{\degree} b_h = 1,\\
&\text{\phantom{such that }}0<\alpha_t<1,\; 0<\beta_t< 1, t\in(0,1), \\
&\text{\phantom{such that }}\alpha_t^2+\beta_t^2 \ge D,\; t\in[0,T],\\
&\text{\phantom{such that }}\left|\dot \beta_t-\frac{\dot\alpha_t\beta_t}{\alpha_t} \right|\leq W,\;t\in[0,T]
\biggr\},
\end{split}
\end{equation}
where the equality constraints on the coefficients $a_h$'s and $b_h$'s are to capture the boundary conditions $(\alpha_0,\beta_0)=(1,0)$ and $(\alpha_1,\beta_1)=(0,1)$, the constraint $\alpha_t^2+\beta_t^2\ge D$ is for a constant $D>0$, which excludes pathological noise schedules that reduce both the data and noise to arbitrarily low levels, and the upper bound $W$ is to exclude noise schedules that change the composition of data and noise too fast. We note that $|\mathcal{S}_\degree|\ge2$, since $\degree \ge 2$.
We can then formally define the class of loss functions under consideration as
\begin{equation}\label{eq:loss-func-class}
\mathcal{C}=
\left\{
\loss_{(\alpha_t,\beta_t)}\colon\R^d\rightarrow \R \;\middle|\; \loss_{(\alpha_t,\beta_t)} \text{ as defined in \eqref{eq:loss-noise-opt}},
(\alpha_t,\beta_t)_{t\in[0,1]}\in \mathcal{S}_{\degree}
\right\}.
\end{equation}

\paragraph{Rewriting the loss function.}

Theorem~\ref{thm:representer} allows us to directly derive a more explicit form for the loss function $\loss_{(\alpha_t,\beta_t)}(\cdot)$, as stated in Corollary~\ref{coro:explicit-loss} below.
The proof of this corollary is straightforward and is given in Appendix~\ref{app:form}.

\begin{corollary}\label{coro:explicit-loss}
Consider the same assumptions as those in Theorem~\ref{thm:representer} and the loss function $\loss_{(\alpha_t,\beta_t)}(\cdot)$ defined in \eqref{eq:loss-noise-opt}.
Let $\omega=(\alpha',\beta',Z',\alpha'',\beta'',Z'')$, where $(\alpha',\beta',Z')$ and $(\alpha'',\beta'',Z'')$ are independent draws from $\mu\otimes N(0,I_d)$.
Then the loss function can be written as
\begin{align}
\loss_{(\alpha_t,\beta_t)}(x)=\frac{1}{M^2}\sum_{i,j\in[M]}\E[\omega]{\frac{1}{T}\int_0^T \E[Z\sim  N(0,I_d)]{F^{i,j}_{(\alpha_t,\beta_t)}(x,t,Z,\omega)}dt},\quad \forall x\in\R^d,\label{eq:explicit-loss}
\end{align}
with
\begin{equation}\label{eq:integrand-functions}
\begin{split}
    &\mspace{23mu}F^{i,j}_{(\alpha_t,\beta_t)}(x,t,Z,\omega)\\
    &=
    T\left(\dot\beta_t-\frac{\dot \alpha_t \beta_t}{\alpha_t}\right)^2\Bigl( \|x\|^2
    -2M\langle x, K_i(\alpha',\beta',Z')C_i^*(\alpha',\beta',Z')\rangle\\
    &\mspace{165mu}+M^2\langle K_i(\alpha',\beta',Z') C_i^*(\alpha',\beta',Z'),K_j(\alpha'',\beta'',Z'') C_j^*(\alpha'',\beta'',Z'')\rangle \Bigr),
\end{split}
\end{equation}
where we have used the following shorthand
\begin{equation}
K_i(\alpha',\beta',Z') = K\bigl((\alpha_t,\beta_t,\alpha_tZ+\beta_tx),(\alpha',\beta',\alpha' Z' + \beta' \tsam_i)\bigr).
\end{equation}
\end{corollary}

\paragraph{Sample complexity bound.}
For any fixed $i,j$, and $\omega=(\alpha',\beta',Z',\alpha'',\beta'',Z'')$, we think of the function $F^{i,j}_{(\alpha_t,\beta_t)}(x,t,Z,\omega)$ in Corollary~\ref{coro:explicit-loss} as a function of $x,t,Z$, parameterized by $(\alpha_t,\beta_t)$.
Let the class of such functions be denoted as
\begin{equation}\label{eq:integrand-classes}
    \mathcal{F}^{i,j,\omega}=\left\{F_{(\alpha_t,\beta_t)}^{i,j}(\cdot,\cdot,\cdot,\omega)\colon \R^d\times[0,T]\times\R^d\rightarrow\R\;\middle|\;(\alpha_t,\beta_t)_{t\in[0,1]}\in\mathcal{S}_\degree \right\}.
\end{equation}
In Theorem~\ref{thm:gen-theorem} below, we show that given an upper bound on the pseudo-dimensions of these function classes, we can obtain a sample complexity guarantee for empirical risk minimization over the class of noise
schedules in $\mathcal{S}_\degree$.

\begin{theorem}\label{thm:gen-theorem}
Assume that the pseudo-dimension of the function class $\mathcal{F}^{i,j,\omega}$ has an upper bound $\mathsf{Pdim}\bigl(\mathcal{F}^{i,j,\omega}\bigr)\leq\Delta$ for all $i,j,\omega$.
We further assume that the support of the data distribution $X\sim p_*$ is within the ball $\{x\in\mathbb{R}^d\colon \|x\|\le R\}$, and that
\[V\triangleq\sum_{i=1}^M\E[\substack{(\alpha',\beta')\sim\mu\\ Z'\sim N(0,I_d)}]{\sup_{\alpha,\beta\in[0,1],z\in\R^d}\left\|K((\alpha,\beta,z),(\alpha',\beta',\alpha'Z'+\beta'\tsam_i))C_i^*(\alpha',\beta',Z')\right\|}<\infty.
\]
Let $H=TW^2(R^2+2RV+V^2)$. 
Then the empirical Rademacher complexity of the loss function class $\mathcal{C}$ on the tuning data samples $(X_1^{\mathsf{tun}},\dots,X_n^{\mathsf{tun}})$ is bounded as
\[\widehat{\mathfrak{R}}_n\left(\mathcal{C} ;X^{\mathsf{tun}}_1,\dots,X^{\mathsf{tun}}_n \right)=O\left( H\sqrt{\frac{\Delta}{n}} \right).
\]
Consequently, let $(\widehat{\alpha_t},\widehat{\beta_t})$ be the noise schedule that minimizes the empirical loss on tuning data samples and let $(\alpha_t^*,\beta_t^*)$ be the noise schedule that minimizes the true loss on the distribution, that is
\[
(\widehat{\alpha_t},\widehat{\beta_t})=\argmin_{(\alpha_t,\beta_t)\in\mathcal{S}_{\degree}}\;\frac{1}{n}\sum_{i=1}^n \loss_{(\alpha_t,\beta_t)}(X^{\mathsf{tun}}_i) \qquad\text{and}\qquad (\alpha_t^*,\beta_t^*)=\argmin_{(\alpha_t,\beta_t)\in\mathcal{S}_{\degree}}\E[X\sim p_*]{\loss_{(\alpha_t,\beta_t)}(X)}.
\]
Then, for every $\epsilon > 0,\delta \in (0,1)$, and $n=O\left(\frac{H^2}{\epsilon^2}\left(\Delta +\log \frac{1}{\delta}\right)\right)$, we have
\begin{equation}
    \E[X\sim p_*]{\loss_{(\widehat{\alpha_t},\widehat{\beta_t})}(X)}-\E[X\sim p_*]{\loss_{(\alpha_t^*,\beta_t^*)}(X)}\le\epsilon,\nonumber
\end{equation}
with probability at least $1-\delta$.
\end{theorem}

\subsection{Instantiation for Gaussian and Laplacian Kernels}
We instantiate \Cref{thm:gen-theorem} for Gaussian and Laplacian kernels with the kernel function
\begin{equation}\label{eq:sep-kern}
    K((\alpha,\beta,y),(\alpha',\beta',y'))=k((\alpha,\beta,y),(\alpha',\beta',y')) B,
\end{equation}
where $B\in\R^{d\times d}$ is a positive semidefinite matrix, and $k$ is a real-valued function specified as follows:
\begin{itemize}
    \item \emph{Gaussian kernel:}
    \[k((\alpha,\beta,y),(\alpha',\beta',y'))=\exp \left(-\frac{(\alpha-\alpha')^2+(\beta-\beta')^2+\|y-y'\|^2}{2\sigma^2}\right),\]
    for some $\sigma>0$;
    \item \emph{Laplacian kernel:}
    \[k((\alpha,\beta,y),(\alpha',\beta',y'))=\exp \left(-\frac{\sqrt{(\alpha-\alpha')^2+(\beta-\beta')^2+\|y-y'\|^2}}{\sigma}\right),\]
    for some $\sigma>0$;
\end{itemize}
Note that these kernel functions satisfy the condition in \eqref{eq:kernormcond} required for Theorem~\ref{thm:representer}.

We first establish an upper bound on the pseudo-dimension of the function class $\mathcal{F}^{i,j,\omega}$ defined in \eqref{eq:integrand-classes} under these kernels.
Then applying Theorem~\ref{thm:gen-theorem}, we directly obtain sample complexity bounds for noise schedule tuning under these kernels.
\begin{lemma}\label{lem:ker-pseudo}
Consider the function class $\mathcal{F}^{i,j,\omega}$.
Under any of the Gaussian and Laplacian kernels with any $\sigma>0$, we have
\[
\sup_{i\in[M],\,j\in[M],\,\omega\in([0,1]^2\times \mathbb{R}^d)^2}\mathsf{Pdim}\bigl(\mathcal{F}^{i,j,\omega}\bigr)=O(\degree^2),
\]
where $\degree$ is the degree of the polynomials for the noise schedule in $\mathcal{S}_{\degree}$.
\end{lemma}

\begin{corollary}\label{cor:gl-instant}
Consider the loss function class $\mathcal{C}$ under any of the Gaussian or Laplacian kernels, and let $H$ be the same parameter defined in Theorem~\ref{thm:gen-theorem}. 
Let $(\widehat{\alpha_t},\widehat{\beta_t})$ be the noise schedule that minimizes the empirical loss on tuning data $(X_i^{\mathsf{tun}})_{i\in [n]}$ and let $(\alpha_t^*,\beta_t^*)$ be the noise schedule that minimizes the true loss on the distribution, that is
\[
(\widehat{\alpha_t},\widehat{\beta_t})=\argmin_{(\alpha_t,\beta_t)\in\mathcal{S}_{\degree}}\;\frac{1}{n}\sum_{i=1}^n \loss_{(\alpha_t,\beta_t)}(X^{\mathsf{tun}}_i) \qquad\text{and}\qquad (\alpha_t^*,\beta_t^*)=\argmin_{(\alpha_t,\beta_t)\in\mathcal{S}_{\degree}}\E[X\sim p_*]{\loss_{(\alpha_t,\beta_t)}(X)}.
\]
Then, for every $\epsilon > 0,\delta \in (0,1)$, and $n=O\left(\left(\degree^2 +\log \frac{1}{\delta}\right)\frac{H^2}{\epsilon^2}\right)$, we have
\begin{equation}
    \E[X\sim p_*]{\loss_{(\widehat{\alpha_t},\widehat{\beta_t})}(X)}-\E[X\sim p_*]{\loss_{(\alpha_t^*,\beta_t^*)}(X)}\le\epsilon,\nonumber
\end{equation}
with probability at least $1-\delta$.    
\end{corollary}

This corollary immediately follows from Theorem~\ref{thm:gen-theorem} and Lemma~\ref{lem:ker-pseudo}, once we verify the following condition (needed for Theorem~\ref{thm:gen-theorem}) for Gaussian and Laplacian kernels:
\[
V=\sum_{i=1}^M\E[\substack{(\alpha',\beta')\sim\mu\\ Z'\sim N(0,I_d)}]{\sup_{\alpha,\beta\in[0,1],z\in\R^d}\left\|K((\alpha,\beta,z),(\alpha',\beta',\alpha'Z'+\beta'\tsam_i))C_i^*(\alpha',\beta',Z')\right\|}<\infty.
\]
In fact, substituting the forms for Gaussian or Laplacian kernels, we obtain
\begin{align}
    V&=\sum_{i=1}^M\E[\substack{(\alpha',\beta')\sim\mu\\ Z'\sim N(0,I_d)}]{\sup_{\alpha,\beta\in[0,1],z\in\R^d}\left\|k((\alpha,\beta,z),(\alpha',\beta',\alpha'Z'+\beta'\tsam_i))BC_i^*(\alpha',\beta',Z')\right\|}\nonumber\\
    &\le \sum_{i=1}^M\E[\substack{(\alpha',\beta')\sim\mu\\ Z'\sim N(0,I_d)}]{\sup_{\alpha,\beta\in[0,1],z\in\R^d}k((\alpha,\beta,z),(\alpha',\beta',\alpha'Z'+\beta'\tsam_i))\cdot\|B\|_2\cdot\|C_i^*(\alpha',\beta',Z')\|}\nonumber\\
    &\leq \|B\|_2\sum_{i=1}^M\E[\substack{(\alpha',\beta')\sim\mu\\ Z'\sim N(0,I_d)}]{\|C_i^*(\alpha',\beta',Z')\|}\nonumber\\
    &<\infty,\nonumber
\end{align}
where $\|B\|_2$ is the spectral norm of matrix $B$, and we have used the fact that $k((\alpha,\beta,z),(\alpha',\beta',\alpha'Z'+\beta'\tsam_i))\leq 1$ for Gaussian and Laplacian kernels and the property of $C_i^*$ from \Cref{thm:representer}.

\section{Kernel Analysis}
\label{sec:proof-representer-d-1}

In this section, we present a proof of Theorem~\ref{thm:representer} (modified representer theorem). 
Recall that the vector-valued RKHS $\HH$ is a space for functions from $[0,1]^2\times \R^d$ to $\R^d$, with a matrix-valued kernel function $K \colon \bigl([0,1]^2 \times \R^d\bigr) \times \bigl([0,1]^2 \times \R^d\bigr) \to \R^{d\times d}$,
which is symmetric, continuous, and it satisfies 
\[
\E[\substack{(\alpha,\beta)\sim\mu\\ Z\sim N(0,I_d)}]
{
\left\|K\bigl((\alpha,\beta,\alpha Z+\beta x),(\alpha,\beta,\alpha Z+\beta x)\bigr)\right\|_{2}
}<\infty,\quad \forall x\in \R^d,
\]
where $\|K\|_2$ the spectral norm of matrix $K$.

The coefficients $C_i^*$ in Theorem~\ref{thm:representer} are functions from $[0,1]^2\times \R^d$ to $\R^d$, belonging to the function space $L^2(\mu\otimes N(0,I_d);\R^d)=\Bigl\{\theta\colon [0,1]^2\times \R^d\to \R^d\;\Bigm |\; \mathbb{E}_{\substack{(\alpha,\beta)\sim\mu\\ Z\sim N(0,I_d)}}\left[\left\|\theta(\alpha,\beta,Z)\right\|^2\right]<\infty\Bigr\}$, where recall that $\mu=\Uniform([0,1]^2)$.
Note that $L^2(\mu\otimes N(0,I_d);\R^d)$ is a Hilbert space, equipped with the following inner product
\begin{equation*}
\langle \theta_1,\theta_2\rangle_{L^2}
=\E[\substack{(\alpha,\beta)\sim\mu\\ Z\sim N(0,I_d)}]{\langle\theta_1(\alpha,\beta,Z),\theta_2(\alpha,\beta,Z)\rangle}.
\end{equation*}

We now introduce a linear operator
$T_i:\HH\to L^2(\mu\otimes N(0,I_d);\R^d)$, $i=1,2,\dots, M$, defined by
\begin{equation*}
(T_i f)(\alpha,\beta,z)
=f\bigl(\alpha,\beta,\alpha z+\beta X_i\bigr),
\qquad f\in\HH,
\end{equation*}
where recall that $X_i$ is the $i$th training data sample.
We show in Lemma~\ref{lem:observation-operator-d} that each $T_i$ is
well-defined, linear, and bounded. Its adjoint is therefore the unique bounded
linear operator $T_i^*:L^2(\mu\otimes N(0,I_d);\R^d)\to\HH$ such that
\begin{equation*}
\langle T_i f,C\rangle_{L^2}
=\langle f,T_i^*C\rangle_{\HH},
\qquad
\forall f\in\HH,\quad
\forall C\in L^2(\mu\otimes N(0,I_d);\R^d).
\end{equation*}
Lemma~\ref{lem:observation-operator-d} also establishes the form of $T_i^*$.
The proof of Lemma~\ref{lem:observation-operator-d} is provided in Appendix~\ref{sec:proof-lem-observation-operator}.

\begin{lemma}
\label{lem:observation-operator-d}
For each $i\in[M]$, the operator
$T_i:\HH\to L^2(\mu\otimes N(0,I_d);\R^d)$ is well-defined,
linear, and bounded. As a result, its adjoint operator
$T_i^*:L^2(\mu\otimes N(0,I_d);\R^d)\to\HH$ is also linear and
bounded. Further, for every $C\in L^2(\mu\otimes N(0,I_d);\R^d)$,
\begin{equation}
\begin{aligned}
(T_i^*C)(\alpha,\beta,y)
={}&
\E[\substack{(\alpha',\beta')\sim\mu\\ Z'\sim N(0,I_d)}]
{
K\Bigl(
(\alpha,\beta,y),
(\alpha',\beta',\alpha'Z'+\beta'X_i)
\Bigr)C(\alpha',\beta',Z')}.
\end{aligned}
\end{equation}
\end{lemma}

\subsubsection*{Proof of Theorem~\ref{thm:representer}}
\begin{proof}
We first connect $\widehat m^*$ to a bilinear form that provides a useful
characterization of $\widehat m^*$. The conclusion of the theorem then follows
from this characterization.

Note that the regularized loss $L_{M,\lambda}(\widehat m)$ can be written as
\begin{equation*}
\begin{aligned}
L_{M,\lambda}(\widehat m)
={}&
\frac{1}{M}\sum_{i=1}^M
\langle T_i\widehat m,T_i\widehat m\rangle_{L^2}
+\lambda\langle\widehat m,\widehat m\rangle_{\HH}
-\frac{2}{M}\sum_{i=1}^M
\langle X_i,T_i\widehat m\rangle_{L^2}
+\frac{1}{M}\sum_{i=1}^M \|X_i\|^2.
\end{aligned}
\end{equation*}
Motivated by this expression, we consider the following bilinear form:
\begin{equation*}
B(f,g)
=\frac{1}{M}\sum_{i=1}^M\langle T_i f,T_i g\rangle_{L^2}
+\lambda\langle f,g\rangle_{\HH},
\qquad f,g\in\HH,
\end{equation*}
and the following linear functional, where the training data sample $X_i$ is viewed as a constant function:
\begin{equation*}
h(g)
=\frac{1}{M}\sum_{i=1}^M\langle X_i,T_i g\rangle_{L^2},
\qquad g\in\HH.
\end{equation*}

We wish to apply the Lax--Milgram theorem \cite{brezis2011functional} to $B$ and $h$, so we first verify
that $B$ satisfies the required boundedness and coercivity properties.
Recall from Lemma~\ref{lem:observation-operator-d} that each $T_i$ is bounded,
and let $\lVert T_i\rVert$ denote its operator norm. Then, for any
$f,g\in\HH$,
\begin{equation*}
\lvert B(f,g)\rvert
\leq
\frac{1}{M}\sum_{i=1}^M
\lVert T_i\rVert^2\lVert f\rVert_{\HH}\lVert g\rVert_{\HH}
+\lambda\lVert f\rVert_{\HH}\lVert g\rVert_{\HH}
=
\left(\frac{1}{M}\sum_{i=1}^M\lVert T_i\rVert^2+\lambda\right)
\lVert f\rVert_{\HH}\lVert g\rVert_{\HH}.
\end{equation*}
Thus, $B$ is bounded. Also, $B(f,f)\geq\lambda\lVert f\rVert_{\HH}^2$ for all $f\in\HH$, so $B$ is coercive. One can verify that $h$ is also bounded. Applying the Lax--Milgram theorem gives a unique $\widetilde m^*\in\HH$ such that
\begin{equation*}
B(\widetilde m^*,g)=h(g),
\qquad \forall g\in\HH.
\end{equation*}

We next show that $\widetilde m^*$ is the unique minimizer of the regularized
loss $L_{M,\lambda}$ in \eqref{eq:loss-regularized}, and hence that $\widehat m^*=\widetilde m^*$. The
regularized loss can be written as $L_{M,\lambda}(\widehat m)
=B(\widehat m,\widehat m)-2h(\widehat m)
+\frac{1}{M}\sum_{i=1}^M\lvert X_i\rvert^2$.
Then, for any $\widehat m\in\HH$, bilinearity and symmetry of $B$ give
\begin{equation*}
\begin{aligned}
L_{M,\lambda}(\widehat m)-L_{M,\lambda}(\widetilde m^*)
={}&B(\widehat m,\widehat m)-2h(\widehat m)
-\Bigl(B(\widetilde m^*,\widetilde m^*)-2h(\widetilde m^*)\Bigr)
\\
={}&2B(\widetilde m^*,\widehat m-\widetilde m^*)
-2h(\widehat m-\widetilde m^*)
+B(\widehat m-\widetilde m^*,\widehat m-\widetilde m^*).
\end{aligned}
\end{equation*}
Using $B(\widetilde m^*,g)=h(g)$, this becomes
\begin{equation*}
L_{M,\lambda}(\widehat m)-L_{M,\lambda}(\widetilde m^*)
=B(\widehat m-\widetilde m^*,\widehat m-\widetilde m^*) \geq\lambda\lVert\widehat m-\widetilde m^*\rVert_{\HH}^2.
\end{equation*}
Therefore, $\widetilde m^*$ is the unique minimizer, and hence
$\widehat m^*=\widetilde m^*$.

We now finish the proof by applying $B(\widehat m^*,g)=h(g)$, which yields
\begin{equation}
\label{eq:normal-equation-expanded}
\frac{1}{M}\sum_{i=1}^M
\langle T_i\widehat m^*,T_i g\rangle_{L^2}
+\lambda\langle\widehat m^*,g\rangle_{\HH}
=\frac{1}{M}\sum_{i=1}^M
\langle X_i,T_i g\rangle_{L^2},\quad \forall g\in \HH.
\end{equation}
Define $C_i^*
=\frac{1}{M\lambda}\bigl(X_i-T_i\widehat m^*\bigr)$, $i=1,2,\dots,M$.
Then \eqref{eq:normal-equation-expanded} implies
\begin{align*}
\lambda\langle\widehat m^*,g\rangle_{\HH}
=\frac{1}{M}\sum_{i=1}^M
\langle X_i-T_i\widehat m^*,T_i g\rangle_{L^2}
=\lambda\sum_{i=1}^M\langle C_i^*,T_i g\rangle_{L^2}
=\lambda\sum_{i=1}^M\langle T_i^*C_i^*,g\rangle_{\HH}
=\lambda\left\langle\sum_{i=1}^M T_i^*C_i^*,g\right\rangle_{\HH}.
\end{align*}
Since $\lambda>0$ and this holds for every $g\in\HH$, we have
\begin{equation*}
\widehat m^*=\sum_{i=1}^M T_i^*C_i^*.
\end{equation*}
Substituting the form of $T_i^*$ from
Lemma~\ref{lem:observation-operator-d} yields the desired equality
\begin{equation*}
\widehat m^*(\alpha,\beta,y)
=\sum_{i=1}^M
\E[\substack{(\alpha',\beta')\sim\mu\\ Z'\sim N(0,I_d)}]
{
K\Bigl(
(\alpha,\beta,y),
(\alpha',\beta',\alpha'Z'+\beta'X_i)
\Bigr)C_i^*(\alpha',\beta',Z')}.
\end{equation*}

\end{proof}

\section{Sample Complexity Results}\label{sec:sample-compl}

In this section, we derive our sample complexity bounds for empirical risk minimization over the class of noise schedules in $\mathcal{S}_\degree$.
In Section~\ref{sec:genthmprf}, we prove Theorem~\ref{thm:gen-theorem}, which is the sample complexity bound provided the pseudo-dimension bound $\mathsf{Pdim}\bigl(\mathcal{F}^{i,j,\omega}\bigr)\leq\Delta$ for all $i,j,\omega$ for the function class $\mathcal{F}^{i,j,\omega}$.
Then in Section~\ref{sec:kercors}, we prove the instantiations of the sample complexity bound results in Corollary~\ref{cor:gl-instant} for Gaussian and Laplacian kernels.
To prove Corollary~\ref{cor:gl-instant}, it suffices to prove Lemma~\ref{lem:ker-pseudo}, which establishes the pseudo-dimension bound $\mathsf{Pdim}\bigl(\mathcal{F}^{i,j,\omega}\bigr)\leq\Delta$ for all $i,j,\omega$ for Gaussian and Laplacian kernels.

\subsection{Proof of \Cref{thm:gen-theorem}}\label{sec:genthmprf}

This proof proceeds in two parts.
We first bound the empirical Rademacher complexity of the loss function class $\mathcal{C}$ in Sections~\ref{sec:bound-covering} and \ref{sec:bound-Rademacher}, and then apply standard uniform convergence results to obtain a sample complexity bound in Section~\ref{sec:uniform-convergence}.

Our approach to bounding the empirical Rademacher complexity of $\mathcal{C}$ is motivated by the structure of the loss functions.
As shown in Corollary~\ref{coro:explicit-loss}, each loss function in $\mathcal{C}$ is obtained by integrating functions from $\mathcal{F}^{i,j,\omega}$ over time, taking an expectation over $\omega$, and averaging over $i$ and $j$.
Accordingly, we first use the pseudo-dimension of $\mathcal{F}^{i,j,\omega}$ to bound its covering number.
We then translate this bound into a covering number bound for the function class $\overline{\mathcal{F}}^{i,j,\omega}$ consisting of the time integrals of functions in $\mathcal{F}^{i,j,\omega}$.
Finally, we apply Dudley's entropy integral to bound the empirical Rademacher complexity of $\overline{\mathcal{F}}^{i,j,\omega}$, and account for the expectation over $\omega$ and the average over $i$ and $j$ to obtain a bound on the empirical Rademacher complexity of $\mathcal{C}$.

\subsubsection{Bounding covering number}\label{sec:bound-covering}
In this section, we consider a function class $\overline{\mathcal{F}}^{i,j,\omega}$ and bound its covering number using the pseudo-dimension bound of the function class $\mathcal{F}^{i,j,\omega}$.
In particular, let
\begin{equation}\label{eq:class-integrated}
\overline{\mathcal{F}}^{i,j,\omega}=\left\{\overline F_{(\alpha_t,\beta_t)}^{i,j,\omega}(\cdot)\colon \R^d \to \R \;\middle|\; (\alpha_t,\beta_t)\in\mathcal{S}_\degree\right\},
\end{equation}
where
\[
\overline F_{(\alpha_t,\beta_t)}^{i,j,\omega}(x)=\frac{1}{T}\int_0^T \E[Z\sim  N(0,I_d)]{F^{i,j}_{(\alpha_t,\beta_t)}(x,t,Z,\omega)}dt.\]
Each such function is the average value of $F^{i,j}_{(\alpha_t,\beta_t)}(x,t,Z,\omega)$ over $t$ and $Z$.

We use the standard definition of the covering number.
Specifically, the covering number of a function class $\mathcal{F}$ for radius $r$ and a function distance metric $\mathsf{dist}$ is the minimum number of balls of radius $r$ in metric $\mathsf{dist}$ required to cover all elements of $\mathcal{F}$, and we denote it by $N(r,\mathcal{F},\mathsf{dist})$. 
For the function class $\overline{\mathcal{F}}^{i,j,\omega}$, we consider the following pseudometric, referred to as the empirical distance:
\begin{equation*}
    d_n(f,g)=\left(\frac{1}{n}\sum_{l=1}^n\left(f(X^{\mathsf{tun}}_l)-g(X^{\mathsf{tun}}_l)\right)^2\right)^{1/2},\qquad f,g\in \overline{\mathcal{F}}^{i,j,\omega}.
\end{equation*}

\begin{lemma}\label{lem:covering-number}
    Consider the function classes $\overline{\mathcal{F}}^{i,j,\omega}$ and $\mathcal{F}^{i,j,\omega}$.
    Assume that $\mathsf{Pdim}\left(\mathcal{F}^{i,j,\omega}\right)\leq \Delta$ for all $i,j,\omega$. 
    Then we have the following bound on the covering number of $\overline{\mathcal{F}}^{i,j,\omega}$, for all $i,j$, and almost all $\omega,$ with respect to the empirical distance $d_n$:
\begin{equation}
    \log N\left(H^{i,j,\omega}u,\overline{\mathcal{F}}^{i,j,\omega},d_n\right)\leq 4\Delta\log{\frac{8e}{u}},\qquad 0<u\le2,\nonumber
\end{equation}
where $H^{i,j,\omega}$ is defined below such that the range of every function in $\overline{\mathcal{F}}^{i,j,\omega}$ and $\mathcal{F}^{i,j,\omega}$ is contained in
the interval $[-H^{i,j,\omega},H^{i,j,\omega}]$:
\begin{gather*}
    H^{i,j,\omega}=TW^2\left(R^2+2MRV_i(\alpha',\beta',Z')+M^2V_i(\alpha',\beta',Z')V_j(\alpha'',\beta'',Z'')\right),
\end{gather*}
with
    \begin{gather*}
     V_i(\alpha',\beta',Z')=\sup_{\alpha,\beta\in[0,1],z\in\R^d}\|K((\alpha,\beta,z),(\alpha',\beta',\alpha'Z'+\beta'\tsam_i))C_i^*(\alpha',\beta',Z')\|.
    \end{gather*}
\end{lemma}
\begin{proof}
We first verify that the range of each function in the function classes $\overline{\mathcal{F}}^{i,j,\omega}$ and $\mathcal{F}^{i,j,\omega}$ is contained in $[-H^{i,j,\omega},H^{i,j,\omega}]$.
Recall that $\mathcal{F}^{i,j,\omega}$ consists of functions $F_{(\alpha_t,\beta_t)}^{i,j}(\cdot,\cdot,\cdot,\omega)$, where
\begin{equation*}
\begin{split}
    &\mspace{23mu}F^{i,j}_{(\alpha_t,\beta_t)}(x,t,Z,\omega)\\
    &=
    T\left(\dot\beta_t-\frac{\dot \alpha_t \beta_t}{\alpha_t}\right)^2\Bigl( \|x\|^2
    -2M\langle x, K_i(\alpha',\beta',Z')C_i^*(\alpha',\beta',Z')\rangle\\
    &\mspace{165mu}+M^2\langle K_i(\alpha',\beta',Z') C_i^*(\alpha',\beta',Z'),K_j(\alpha'',\beta'',Z'') C_j^*(\alpha'',\beta'',Z'')\rangle \Bigr).
\end{split}
\end{equation*}
Thus, for any $x$ with $\|x\|\le R$, $t\in[0,T]$, and $Z\in \R^d$,
\begin{align*}
    &\mspace{23mu}\left|F^{i,j}_{(\alpha_t,\beta_t)}(x,t,Z,\omega)\right|\\
    &\leq T \left|\dot\beta_t-\frac{\dot \alpha_t \beta_t}{\alpha_t}\right|^2 \Bigl(\|x\|^2+2M \|x\|\cdot\|K_i(\alpha',\beta',Z') C_i^*(\alpha',\beta',Z')\|\\ &\mspace{150mu}+M^2\|K_i(\alpha',\beta',Z')C_i^*(\alpha',\beta',Z')\|\cdot\|K_j(\alpha'',\beta'',Z'')C_j^*(\alpha'',\beta'',Z'')\|\Bigr)\\
    &\leq TW^2\left(R^2+2MRV_i(\alpha',\beta',Z')+M^2V_i(\alpha',\beta',Z')V_j(\alpha'',\beta'',Z'')\right)\\
    &=H^{i,j,\omega}.
\end{align*}
Now for every function $\overline F_{(\alpha_t,\beta_t)}^{i,j,\omega}$ in $\overline{\mathcal{F}}^{i,j,\omega}$, since it is the average value of $F^{i,j}_{(\alpha_t,\beta_t)}(x,t,Z,\omega)$ over $t$ and $Z$,  it is easy to see that for any $x$ with $\|x\|\le R$,
\[
\left|\overline F_{(\alpha_t,\beta_t)}^{i,j,\omega}(x)\right|\le H^{i,j,\omega}.
\]
Note that $H^{i,j,\omega}<\infty$ for all $i,j$ and almost all $\omega$ since we have assumed that the $V$ defined in Theorem~\ref{thm:gen-theorem}, which is an average version of $H^{i,j,\omega}$, is finite.

We next prove an upper bound on the covering number of $\overline{\mathcal{F}}^{i,j,\omega}$
using the covering number of $\mathcal{F}^{i,j,\omega}$.
For the function class $\mathcal{F}^{i,j,\omega}$, we consider the distance induced by the following $L_2$ norm
\begin{gather}
    \|f\|_{L_2}=\left(\frac{1}{nT}\sum_{l=1}^n\int_0^T\E[Z\sim  N(0,I_d)]{|f(X^{\mathsf{tun}}_l,t,Z)|^2}dt\right)^{1/2},\qquad f\in \mathcal{F}^{i,j,\omega}.\label{eq:l2_norm_metric}
\end{gather}
Then for any two functions in $\overline{\mathcal{F}}^{i,j,\omega}$, say $\overline{F}^{i,j,\omega}_{(\alpha_t,\beta_t)}$ and $\overline F^{i,j,\omega}_{(\alpha_t',\beta_t')}$, we have that their $d_n$ distance is no larger than this $L_2$ distance between the corresponding functions $F^{i,j}_{(\alpha_t,\beta_t)}(\cdot,\cdot,\cdot,\omega)$ and $F^{i,j}_{(\alpha_t',\beta_t')}(\cdot,\cdot,\cdot,\omega)$ in $\mathcal{F}^{i,j,\omega}$:
\begin{align}
    &\mspace{23mu}d_n\left(\overline F^{i,j,\omega}_{(\alpha_t,\beta_t)},\overline F^{i,j,\omega}_{(\alpha_t',\beta_t')}\right)^2\nonumber\\
    &=\frac{1}{n}\sum_{l=1}^n\left[\frac{1}{T}\int_0^T\E[Z\sim  N(0,I_d)]{F^{i,j}_{(\alpha_t,\beta_t)}(X^{\mathsf{tun}}_l,t,Z,\omega)-F^{i,j}_{(\alpha_t',\beta_t')}(X^{\mathsf{tun}}_l,t,Z,\omega)}dt\right]^2 \nonumber\\
    &\leq \frac{1}{n}\sum_{l=1}^n\frac{1}{T}\int_0^T\E[Z\sim  N(0,I_d)]{\left(F^{i,j}_{(\alpha_t,\beta_t)}(X^{\mathsf{tun}}_l,t,Z,\omega)-F^{i,j}_{(\alpha_t',\beta_t')}(X^{\mathsf{tun}}_l,t,Z,\omega)\right)^2}dt \nonumber\\
    &=\left\|  F^{i,j}_{(\alpha_t,\beta_t)}(\cdot,\cdot,\cdot,\omega)-F^{i,j}_{(\alpha_t',\beta_t')}(\cdot,\cdot,\cdot,\omega)\right\|_{L^2}^2,\nonumber
\end{align}
where the inequality follows from Jensen's inequality. 
As a result, any cover of $\mathcal{F}^{i,j,\omega}$ by $L_2$ balls of radius $r$ induces a cover of $\overline{\mathcal{F}}^{i,j,\omega}$ by at most as many $d_n$ balls of radius $r$.
Therefore, for any radius~$r$,
\begin{equation}\label{eq:covnums}
N(r,\overline{\mathcal{F}}^{i,j,\omega},d_n)\leq N(r,{\mathcal{F}}^{i,j,\omega},L_2).
\end{equation}

What remains now is to upper bound the covering number of $\mathcal{F}^{i,j,\omega}$ using its pseudo-dimension.
By Lemma~\ref{lem:covnumexbound} in Appendix~\ref{app:sample-compl}, which follows from \cite[Theorem 18.5]{ABnnl}, we have that for any $u$ with $0<u\le 2$,
\begin{align}
    \log N(H^{i,j,\omega}u,\mathcal{F}^{i,j,\omega},L_2)&\leq \log\left( 2\left( \frac{8e}{u^2}\log\frac{32e}{u^2}\right)^{\Delta}\right)\nonumber\\
    &\leq \Delta\left(\log\frac{8e}{u^2}+\log\log\frac{32e}{u^2}\right)+\log 2\nonumber\\
    &\le 2\Delta\log\frac{8e}{u^2}+1\nonumber\\
    &\le 4\Delta\log{\frac{8e}{u}},\label{eq:covnumbound}
\end{align}
where in the last inequality we used the fact that $\Delta\ge1$ as $|\mathcal{S}_\degree|>1$.
Combining \eqref{eq:covnums} and \eqref{eq:covnumbound} completes the proof.

\end{proof}

\subsubsection{Bounding empirical Rademacher complexity}\label{sec:bound-Rademacher}

In this section, we derive an upper bound on the empirical Rademacher complexity of the class of loss functions $\mathcal{C}$, using the covering number bound on the function class $\overline{\mathcal{F}}^{i,j,\omega}$ in Lemma~\ref{lem:covering-number}.
The empirical Rademacher complexity of the function $\mathcal{C}$ is defined on the $n$ tuning data samples and denoted as $\widehat{\mathfrak{R}}_n\left(\mathcal{C} ;X^{\mathsf{tun}}_1,\dots,X^{\mathsf{tun}}_n \right)$, i.e.,
\[
\widehat{\mathfrak{R}}_n\left(\mathcal{C} ;X^{\mathsf{tun}}_1,\dots,X^{\mathsf{tun}}_n \right) = \E[\epsilon_1,\dots,\epsilon_n]{\sup_{(\alpha_t,\beta_t)\in \mathcal{S}_{\degree}} \frac{1}{n}\sum_{l=1}^n \epsilon_l\loss_{(\alpha_t,\beta_t)}(X^{\mathsf{tun}}_l)},
\]
where $\epsilon_1,\dots,\epsilon_n$ are i.i.d.\ random variables independent of everything else with $\P{\epsilon_l=1}=\P{\epsilon_l=-1}=1/2$.

\begin{lemma}\label{lem:Rademacher}
    Consider the loss function class $\mathcal{C}$ and the function class $\overline{\mathcal{F}}^{i,j,\omega}$ introduced in \eqref{eq:class-integrated}.
    Given the covering number bound in Lemma~\ref{lem:covering-number}, i.e., $\log N\bigl(H^{i,j,\omega}u,\overline{\mathcal{F}}^{i,j,\omega},d_n\bigr)\leq 4\Delta\log{\frac{8e}{u}}$ for all $0<u\le2$, and all $i,j,$ and almost all $\omega$,
    it holds that for all possible tuning data samples $X^{\mathsf{tun}}_1,\dots,X^{\mathsf{tun}}_n$,
    \[\widehat{\mathfrak{R}}_n\left(\mathcal{C} ;X^{\mathsf{tun}}_1,\dots,X^{\mathsf{tun}}_n \right)=O\left( H\sqrt{\frac{\Delta}{n}} \right),
    \]
    where $H$ is as defined in Theorem~\ref{thm:gen-theorem}.
\end{lemma}
\begin{proof}
Recall that we can write each loss function $\loss_{(\alpha_t,\beta_t)}$ in $\mathcal{C}$ as
\begin{align*}
\loss_{(\alpha_t,\beta_t)}(x)&=\frac{1}{M^2}\sum_{i,j\in[M]}\E[\omega]{\frac{1}{T}\int_0^T \E[Z\sim  N(0,I_d)]{F^{i,j}_{(\alpha_t,\beta_t)}(x,t,Z,\omega)}dt}\\
&=\frac{1}{M^2}\sum_{i,j\in[M]}\E[\omega]{\overline F^{i,j,\omega}_{(\alpha_t,\beta_t)}(x)}.
\end{align*}
Therefore,
\begin{align}
    \widehat{\mathfrak{R}}_n\left(\mathcal{C} ;X^{\mathsf{tun}}_1,\dots,X^{\mathsf{tun}}_n \right) &= \E[\epsilon_1,\dots,\epsilon_n]{\sup_{(\alpha_t,\beta_t)} \frac{1}{n}\sum_{l=1}^n \epsilon_l\loss_{(\alpha_t,\beta_t)}(X^{\mathsf{tun}}_l)}\nonumber\\
    &=\frac{1}{M^2}\E[\epsilon_1,\dots,\epsilon_n]{\sup_{(\alpha_t,\beta_t)} \frac{1}{n} \sum_{l=1}^{n}\sum_{i,j\in[M]}\E[\omega]{\epsilon_l\overline F^{i,j,\omega}_{(\alpha_t,\beta_t)}(X^{\mathsf{tun}}_l)}}\nonumber\\
    &\le \frac{1}{M^2}\sum_{i,j\in[M]}\E[\omega]{\E[\epsilon_1,\dots,\epsilon_n]{\sup_{(\alpha_t,\beta_t)} \frac{1}{n} \sum_{l=1}^{n}\epsilon_l {\overline F^{i,j}_{(\alpha_t,\beta_t),\omega}(X^{\mathsf{tun}}_l)} }}\nonumber\\
    &=\frac{1}{M^2}\sum_{i,j\in[M]}\E[\omega]{\widehat{\mathfrak{R}}_n\left(\overline{\mathcal{F}}^{i,j,\omega} ;X^{\mathsf{tun}}_1,\dots,X^{\mathsf{tun}}_n \right)},\label{eq:bound-1}
\end{align}
where $\epsilon_1,\dots,\epsilon_n$ are i.i.d.\ random variables independent of everything else with $\P{\epsilon_l=1}=\P{\epsilon_l=-1}=1/2$, and we have used the inequality $\sup_{\theta\in\Theta}\E{X_{\theta}}\leq \E{\sup_{\theta\in\Theta}X_{\theta}}$.

Now it suffices to bound the empirical Rademacher complexity of the function class $\overline{\mathcal{F}}^{i,j,\omega}$, $\widehat{\mathfrak{R}}_n\bigl(\overline{\mathcal{F}}^{i,j,\omega} ;X^{\mathsf{tun}}_1,\dots,X^{\mathsf{tun}}_n \bigr)$.
Recall that each function in $\overline{\mathcal{F}}^{i,j,\omega}$ has its range contained in the interval $[-H^{i,j,\omega},H^{i,j,\omega}]$, as proved in Lemma~\ref{lem:covering-number}.
We now apply a version of Dudley's entropy bound that follows from Theorem~5.22 in \cite{Wainwright_2019}. For completeness, we state and prove this version as Corollary~\ref{cor:dudleyfromwain} in Appendix~\ref{app:sample-compl}.
With this bound,
we have that for all $i,j$, and almost all $\omega$,
\begin{align*}
\widehat{\mathfrak{R}}_n\left(\overline{\mathcal{F}}^{i,j,\omega} ;X^{\mathsf{tun}}_1,\dots,X^{\mathsf{tun}}_n \right)&\le 32 \bigintsss_0^{2H^{i,j,\omega}}\sqrt{\frac{\log N\left(r,\overline{\mathcal{F}}^{i,j,\omega},d_n\right)}{n}} dr\\
& \le \frac{32}{\sqrt{n}}\bigintsss_0^{2H^{i,j,\omega}} \sqrt{4\Delta\log\frac{8eH^{i,j,\omega}}{r}}\ dr\\
&\le \frac{32\sqrt{4\Delta} H^{i,j,\omega}}{\sqrt{n}}\int_0^2\sqrt{\log\frac{8e}{u}}du\\
&=O\left( H^{i,j,\omega}\sqrt{\frac{\Delta}{n}} \right).
\end{align*}
Plugging this into the bound in \eqref{eq:bound-1} gives
\begin{align*}
\widehat{\mathfrak{R}}_n\left(\mathcal{C} ;X^{\mathsf{tun}}_1,\dots,X^{\mathsf{tun}}_n \right)
&= \frac{1}{M^2}\sum_{i,j\in[M]}\E[\omega]{O\left( H^{i,j,\omega}\sqrt{\frac{\Delta}{n}} \right)}=O\left( H\sqrt{\frac{\Delta}{n}} \right),
\end{align*}
where we have used the fact that $\frac{1}{M^2}\sum_{i,j\in[M]}\E[\omega]{H^{i,j,\omega}}=H\triangleq TW^2(R^2+2RV+V^2)$, which follows from $\sum_{i\in[M]} \E[\omega]{V_i(\alpha',\beta',Z')}=V$.
This completes the proof.
\end{proof}

\subsubsection{Sample Complexity Guarantees for Uniform Convergence}
\label{sec:uniform-convergence}

We now use the empirical Rademacher complexity bound for the loss function class $\mathcal{C}$ from Lemma~\ref{lem:Rademacher} to derive the sample complexity bound in Theorem~\ref{thm:gen-theorem}.
Recall that $(\widehat{\alpha_t},\widehat{\beta_t})$ denotes the noise schedule that minimizes the empirical loss on tuning data $(X_i^{\mathsf{tun}})_{i\in [n]}$, and $(\alpha_t^*,\beta_t^*)$ denotes the noise schedule that minimizes the true loss on the distribution, i.e.,
\[
(\widehat{\alpha_t},\widehat{\beta_t})=\argmin_{(\alpha_t,\beta_t)\in\mathcal{S}_{\degree}}\;\frac{1}{n}\sum_{i=1}^n \loss_{(\alpha_t,\beta_t)}(X^{\mathsf{tun}}_i) \qquad\text{and}\qquad (\alpha_t^*,\beta_t^*)=\argmin_{(\alpha_t,\beta_t)\in\mathcal{S}_{\degree}}\E[X\sim p_*]{\loss_{(\alpha_t,\beta_t)}(X)}.
\]
By \cite[Theorem~26.5]{shalev2014understanding}, we have that with probability at least $1-\delta$,
\begin{align}
    \E[X\sim p_*]{\loss_{(\widehat\alpha_t,\widehat\beta_t)}(X)}-\E[X\sim p_*]{\loss_{(\alpha_t^*,\beta_t^*)}(X)}&\le 2\widehat{\mathfrak{R}}_n\left(\mathcal{C} ;X^{\mathsf{tun}}_1,\dots,X^{\mathsf{tun}}_n \right)+5H\sqrt{\frac{2\log(8/\delta)}{n}}\nonumber\\
    &\le 2cH\sqrt{\frac{\Delta}{n}}+5H\sqrt{\frac{2\log(8/\delta)}{n}}\nonumber\\
    &=O\left(H\sqrt{\frac{\Delta+\log(1/\delta)}{n}}\right).\nonumber
\end{align}

Thus, if we want this quantity to be at most $\epsilon$, then it suffices if
\begin{equation}
    n\ge C\left(\frac{H^2}{\epsilon^2}\left(\Delta+\log\frac{1}{\delta}\right) \right) \nonumber
\end{equation}
tuning samples are used, for some universal constant $C$.
Therefore, \Cref{thm:gen-theorem} follows.

\subsection{Instantiation for Gaussian and Laplacian Kernels}\label{sec:kercors}
In this section, we prove the instantiation results for Gaussian and Laplacian kernels.
In particular, it suffices to prove the pseudo-dimension bound for the function class $\mathcal{F}^{i,j,\omega}$  in Lemma~\ref{lem:ker-pseudo} for Gaussian and Laplacian kernels.
One technical tool in our analysis is the Pfaffian GJ framework developed in \citep{balcan2025algorithmconfigurationstructuredpfaffian}.
We first provide a brief overview of the Pfaffian GJ framework in Section~\ref{sec:pfgjoverview}.
We then prove the pseudo-dimension bound for Gaussian kernels in Section~\ref{sec:pdim-Gaussian} and for Laplacian kernels in Section~\ref{sec:pdim-Laplacian}. 

\subsubsection{Pfaffian GJ Framework Overview}\label{sec:pfgjoverview}
The Pfaffian GJ framework is a framework for bounding the pseudo-dimension of a class of functions.
In this section, we provide a brief overview of a special case of this framework.
In particular, consider a class of loss functions $\mathcal{U} = \{u_{\boldsymbol{a}}\colon \mathcal{X} \rightarrow \R \mid \boldsymbol{a} \in \R^m\}$, i.e., functions parameterized by $\boldsymbol{a}\in\R^m$.
Under the Pfaffian GJ framework, we first fix a problem instance $\boldsymbol{x}\in\mathcal{X}$ and view $u_{\boldsymbol{a}}(\boldsymbol{x})$ as a function of $\boldsymbol{a}\in\R^m$.
We next construct a Pfaffian chain \cite{Khovanskii_80,khovanski91,Vorobjov2004ComplexityOC}, and use its components to evaluate $\mathsf{sign}(u_{\boldsymbol{a}}(\boldsymbol{x}) - r)$ for a threshold $r$.
Then we can obtain an upper bound on the pseudo-dimension of $\mathcal{U}$ by quantifying the complexity of this Pfaffian chain.

\paragraph{Step A: Pfaffian chains.} We first introduce the definition of a \textit{Pfaffian chain}. Intuitively, a Pfaffian chain consists of an ordered sequence of functions, in which the derivative of each function can be represented as a polynomial of the variables and previous functions in the sequence. 
\begin{definition}[Pfaffian Chains] \label{def:pfaffian-chain}
A Pfaffian chain on $\R^m$ is a sequence of $q\in\Z_+$ real analytic functions $\eta_1,\eta_2,\dots,\eta_q$ with domain $\R^m$, such that the partial derivatives satisfy that
\begin{equation*}
    \begin{aligned}
        \frac{\partial \eta_j}{\partial a_i}(\boldsymbol{a}) = P_{i, j}(\boldsymbol{a}, \eta_1(\boldsymbol{a}), \eta_2(\boldsymbol{a}),\dots, \eta_j(\boldsymbol{a})), \quad \text{for all } i\in[m],j\in [q],
    \end{aligned}
\end{equation*}
where each $P_{i,j}(\boldsymbol{a}, \eta_1(\boldsymbol{a}), \eta_2(\boldsymbol{a}),\dots, \eta_j(\boldsymbol{a}))$ is a polynomial in $\boldsymbol{a},\eta_1(\boldsymbol{a}), \eta_2(\boldsymbol{a}),\dots, \eta_j(\boldsymbol{a})$.
We say that this Pfaffian chain has length $q$ and a Pfaffian degree of $\max_{i\in[m], j\in [q]}\deg(P_{i, j})$.
\end{definition}

With this, we further define \emph{Pfaffian functions} over a Pfaffian chain, which are polynomial functions of the variables and functions in a Pfaffian chain.
\begin{definition}[Pfaffian Functions]
\label{def:pfaffian-function}
Consider a Pfaffian chain $\eta_1,\eta_2,\dots,\eta_q$ of length $q\in\Z_+$ on $\R^m$.
A Pfaffian function $g\colon \R^m\to \R$ over this chain is a function of the form $g(\boldsymbol{a})=Q(\boldsymbol{a}, \eta_1(\boldsymbol{a}),\eta_2(\boldsymbol{a}), \dots, \eta_q(\boldsymbol{a}))$ for some polynomial $Q$.
The degree of the Pfaffian function $g$ is the degree of the polynomial $Q$.
\end{definition}

\paragraph{Step B: Pfaffian GJ evaluator functions.} Recall that our ultimate goal is to evaluate $\mathsf{sign}(u_{\boldsymbol{a}}(\boldsymbol{x}) - r)$ for a given threshold $r$. The next definition is the last ingredient we need.
\begin{definition}[Pfaffian GJ Evaluator Functions]\label{def:paffian-gj-algorithm}
A \textit{Pfaffian GJ evaluator function} $\Gamma$ with input $\boldsymbol{a}=(a_1,a_2,\dots,a_m) \in \R^m$
is a Pfaffian function over a Pfaffian chain, for which it is true that
\[
\mathsf{sign}(\Gamma(\boldsymbol{a}))=\mathsf{sign}(u_{\boldsymbol{a}}(\boldsymbol{x}) - r).
\]
\end{definition}

\paragraph{Step C: Bounding the pseudo-dimension.}

We now present a direct corollary of \cite[Theorem~4.2]{balcan2025algorithmconfigurationstructuredpfaffian}, which is derived by considering evaluator functions instead of evaluator algorithms.

\begin{corollary} \label{cor:pfaffian-gj-evaluator}
Consider a class of functions $\mathcal{U} = \{u_{\boldsymbol{a}}\colon \mathcal{X} \rightarrow \R \mid \boldsymbol{a} \in \R^m\}$, i.e., functions parameterized by $\boldsymbol{a}\in\R^m$.
Assume that for each $\boldsymbol{x} \in \mathcal{X}$ and $r \in \R$, there is a Pfaffian GJ evaluator function $\Gamma_{\boldsymbol{x}, r}$ with input $\boldsymbol{a}$, that outputs $\mathsf{sign}(u_{\boldsymbol{a}}(\boldsymbol{x}) - r)$.
Suppose the function $\Gamma_{\boldsymbol{x}, r}$ is over a Pfaffian chain $\mathcal{C}_{\boldsymbol{x}, r}$ of length at most $q$ and Pfaffian degree at most $D$. 
Further, assume that $\Gamma_{\boldsymbol{x}, r}$ has degree at most $\Delta$.
Then, 
    \[
    \mathsf{Pdim}(\mathcal{U}) \le m^2q^2+2mq\log(\Delta + D)+4mq\log m +2m\log (\Delta) + 16m.
    \]
\end{corollary}

\subsubsection{Pseudo-Dimension Bound for Gaussian Kernels}
\label{sec:pdim-Gaussian}

In this subsection, we prove the pseudo-dimension bound for the function class $\mathcal{F}^{i,j,\omega}$ in Lemma~\ref{lem:ker-pseudo} for Gaussian kernels.
That is, we show that for any Gaussian kernel,
\[
\sup_{i\in[M],\,j\in[M],\,\omega\in([0,1]^2\times \mathbb{R}^d)^2}\mathsf{Pdim}\bigl(\mathcal{F}^{i,j,\omega}\bigr)=O(\degree^2).
\]

\paragraph{Transforming $\mathcal{F}^{i,j,\omega}$ into $\hat{\mathcal{F}}^{i,j,\omega}$.}
We first transform the functions $F^{i,j}_{(\alpha_t,\beta_t)}(\cdot,\cdot,\cdot,\omega)$ in $\mathcal{F}^{i,j,\omega}$ to obtain a new function class $\hat{\mathcal{F}}^{i,j,\omega}$, whose functions have a form that is easier to analyze.
We will show that $\mathsf{Pdim}\bigl(\mathcal{F}^{i,j,\omega}\bigr)\leq\mathsf{Pdim}\bigl(\hat{\mathcal{F}}^{i,j,\omega}\bigr)$.
Thus, to bound the pseudo-dimension of $\mathcal{F}^{i,j,\omega}$, it suffices to bound that of $\hat{\mathcal{F}}^{i,j,\omega}$.

Recall that the functions $F^{i,j}_{(\alpha_t,\beta_t)}(\cdot,\cdot,\cdot,\omega)$ in $\mathcal{F}^{i,j,\omega}$ have the following form
\begin{equation*}
\begin{split}
    &\mspace{23mu}F^{i,j}_{(\alpha_t,\beta_t)}(x,t,Z,\omega)\\
    &=
    T\left(\dot\beta_t-\frac{\dot \alpha_t \beta_t}{\alpha_t}\right)^2\Bigl( \|x\|^2
    -2M\langle x, K_i(\alpha',\beta',Z')C_i^*(\alpha',\beta',Z')\rangle\\
    &\mspace{165mu}+M^2\langle K_i(\alpha',\beta',Z') C_i^*(\alpha',\beta',Z'),K_j(\alpha'',\beta'',Z'') C_j^*(\alpha'',\beta'',Z'')\rangle \Bigr).
\end{split}
\end{equation*}
This expression for $F^{i,j}_{(\alpha_t,\beta_t)}(x,t,Z,\omega)$ contains $\alpha_t^2$ in the denominator, which complicates the analysis. 
However, note that for every noise schedule in $\mathcal{S}_\degree$, we have $\alpha_t>0$ for all $t\in[0,T]$. 
We therefore consider the transformed functions $\alpha_t^2F^{i,j}_{(\alpha_t,\beta_t)}(x,t,Z,\omega)-\alpha_t^2\rho$, where $(x,t,Z,\rho)$ are the inputs, with $\rho\in\mathbb{R}$. 
This transformation eliminates the denominator while preserving the sign of $F^{i,j}_{(\alpha_t,\beta_t)}(x,t,Z,\omega)-\rho$, which will be analyzed to bound the pseudo-dimension.

To further simplify the analysis, we enlarge the class of noise schedules by requiring only that $\alpha_t$ and $\beta_t$ have the prescribed polynomial form, without imposing the other constraints defining $\mathcal{S}_\degree$.

Combining the above, we define the following function class:
\begin{equation}\label{eq:hat-class}
\begin{split}
\hat{\mathcal{F}}^{i,j,\omega}=\biggl\{
&\;\hat{F}^{i,j,\omega}_{(\alpha_t,\beta_t)}\colon \R^d\times[0,T]\times \R^d\times \R\to \R\\
&\biggm|\; \hat{F}^{i,j,\omega}_{(\alpha_t,\beta_t)}(x,t,Z,\rho)=\alpha_t^2F^{i,j}_{(\alpha_t,\beta_t)}(x,t,Z,\omega)-\alpha_t^2\rho,\\
&\mspace{23mu}\text{where }\ 
\alpha_t = \sum_{h=0}^{\degree} a_h t^h,\;
\beta_t = \sum_{h=0}^{\degree} b_h t^h,\;t\in[0,1],\\
&\mspace{80mu} a_h\in\R, b_h\in \R,h=0,1,\dots,\degree,\\
&\mspace{80mu} a_0=1,\; \sum_{h=0}^{\degree} a_h=0,\; b_0 = 0,\; \sum_{h=0}^{\degree} b_h = 1
\biggr\}.
\end{split}
\end{equation}
Note that the parameterization of $(\alpha_t,\beta_t)$ here is equivalent to
\[
\alpha_t=1-t+\sum_{h=2}^{\degree} a_h(t^h - t),\quad \beta_t=t+\sum_{h=2}^{\degree} b_h(t^h - t).
\]
Thus the function class $\hat{\mathcal{F}}^{i,j,\omega}$ can be viewed as being parameterized by $(a_2,\dots,a_\degree,b_2,\dots,b_\degree)\in\R^{2\degree - 2}$.

\begin{lemma}\label{lem:unbounded-domain}
$\mathsf{Pdim}\bigl({\mathcal{F}^{i,j,\omega}}\bigr)\leq\mathsf{Pdim}\bigl(\hat{\mathcal{F}}^{i,j,\omega}\bigr)$.
\end{lemma}
\begin{proof}
Suppose that $\mathcal{F}^{i,j,\omega}$ pseudo-shatters $m$ tuples $(x_l,t_l,Z_l)$, $l\in[m]$. 
By definition, there exist corresponding thresholds $r_1,r_2,\dots,r_m$ such that for any sign pattern $s=(s_1,s_2,\dots,s_m)\in\{0,1\}^m$, there exists a noise schedule $(\alpha_t^s,\beta_t^s)\in \mathcal{S}_\degree$ satisfying
\[
\mathsf{sign}\left(F^{i,j}_{(\alpha_t^s,\beta_t^s)}(x_l,t_l,Z_l,\omega)-r_l\right)=s_l,\quad \forall l=1,2,\dots,m,
\]
where recall that the sign function $\mathsf{sign}(a)=1$ if $a\ge 0$ and $\mathsf{sign}(a)=0$ otherwise.
Note that for each $s$, since $(\alpha_t,\beta_t)^{s}\in \mathcal{S}_\degree$, we know that $\alpha_t^s>0$ for all $t\in [0,T]$.

It now suffices to find $m$ tuples $(x_l',t_l',Z_l',\rho_l)_{l\in[m]}$ that are pseudo-shattered by $\hat{\mathcal{F}}^{i,j,\omega}$, which will imply that $\mathsf{Pdim}\bigl({\mathcal{F}^{i,j,\omega}}\bigr)\leq\mathsf{Pdim}\bigl(\hat{\mathcal{F}}^{i,j,\omega}\bigr)$. 
We construct these $m$ tuples below.
For each $l\in[m]$, let $(x_l',t_l',Z_l',\rho_l)=(x_l,t_l,Z_l,r_l)$. 
Then let $r_l'=0$ be the new corresponding threshold.
With this construction, we have for each $s\in\{0,1\}^m$,
\begin{align*}
&\mspace{23mu}\mathsf{sign}\left(\hat{F}^{i,j,\omega}_{(\alpha_t^s,\beta_t^s)}(x_l',t_l',Z_l',\rho_l)-r_l'\right)\\
&=\mathsf{sign}\left(\alpha_t^2F^{i,j}_{(\alpha_t^s,\beta_t^s)}(x_l',t_l',Z_l',\omega)-\alpha_t^2\rho_l-r_l'\right)\\
&=\mathsf{sign}\left(\alpha_t^2F^{i,j}_{(\alpha_t^s,\beta_t^s)}(x_l,t_l,Z_l,\omega)-\alpha_t^2 r_l-0\right)\\
&=\mathsf{sign}\left(F^{i,j}_{(\alpha_t^s,\beta_t^s)}(x_l,t_l,Z_l,\omega)-r_l\right)\\
&=s_l,
\end{align*}
where we have used the fact that $\alpha_t^s>0$ for all $t\in[0,T]$.
Since the requirement on the noise schedules is relaxed for the function class $\hat{\mathcal{F}}^{i,j,\omega}$, the noise schedule $(\alpha_t^s,\beta_t^s)$ is feasible for $\hat{\mathcal{F}}^{i,j,\omega}$.
This completes the proof.
\end{proof}

\paragraph{Functions in $\hat{\mathcal{F}}^{i,j,\omega}$ under Gaussian kernels.}
We now write each function $\hat{F}^{i,j,\omega}_{(\alpha_t,\beta_t)}\in \hat{\mathcal{F}}^{i,j,\omega}$ more explicitly assuming Gaussian kernels.
Substituting into $\hat{F}^{i,j,\omega}_{(\alpha_t,\beta_t)}$ the form of the function $F^{i,j}_{(\alpha_t,\beta_t)}(\cdot,\cdot,\cdot,\omega)$ and the Gaussian kernel $K((\alpha,\beta,y),(\alpha',\beta',y'))=k((\alpha,\beta,y),(\alpha',\beta',y')) B$,
where
\[k((\alpha,\beta,y),(\alpha',\beta',y'))=\exp \left(-\frac{(\alpha-\alpha')^2+(\beta-\beta')^2+\|y-y'\|^2}{2\sigma^2}\right),\]
we get
\begin{equation}\label{eq:expkerfun}
\begin{split}
&\mspace{23mu}\hat{F}^{i,j,\omega}_{(\alpha_t,\beta_t)}(x,t,Z,\rho)\\
&=\alpha_t^2(F^{i,j}_{(\alpha_t,\beta_t)}(x,t,Z,\omega)-\rho)\\
&=
T\left(\alpha_t\dot\beta_t-\dot \alpha_t \beta_t\right)^2\\
&\mspace{23mu}\cdot\Bigl( \|x\|^2
-2M\cdot k_i^{(\alpha',\beta',Z')}(\alpha_t,\beta_t)\cdot \langle x, BC_i^*(\alpha',\beta',Z')\rangle\\
&\mspace{50mu}+M^2\cdot k_i^{(\alpha',\beta',Z')}(\alpha_t,\beta_t)\cdot k_j^{(\alpha'',\beta'',Z'')}(\alpha_t,\beta_t)\cdot \langle  BC_i^*(\alpha',\beta',Z'), BC_j^*(\alpha'',\beta'',Z'')\rangle \Bigr)\\
&\mspace{23mu}-\alpha_t^2\rho,
\end{split}
\end{equation}
where
\begin{align}
k_i^{(\alpha',\beta',Z')}(\alpha_t,\beta_t)&=k\bigl((\alpha_t,\beta_t,\alpha_tZ+\beta_tx),(\alpha',\beta',\alpha' Z' + \beta' \tsam_i)\bigr)\nonumber\\
&=\exp \left(-\frac{(\alpha_t-\alpha')^2+(\beta_t-\beta')^2+\|\alpha_tZ+\beta_tx-\alpha'Z'-\beta'\tsam_i\|^2}{2\sigma^2}\right).\label{eq:ki}
\end{align}
Note that in the expression of $\hat{F}^{i,j,\omega}_{(\alpha_t,\beta_t)}(x,t,Z,\rho)$, the terms that depend on the noise schedule $(\alpha_t,\beta_t)$ are the following: $\bigl(\alpha_t\dot\beta_t-\dot \alpha_t \beta_t\bigr)^2, k_i^{(\alpha',\beta',Z')}(\alpha_t,\beta_t), k_j^{(\alpha'',\beta'',Z'')}(\alpha_t,\beta_t), \alpha_t^2\rho$.

\paragraph{Pfaffian chain construction.}
We now use the Pfaffian GJ framework to derive a pseudo-dimension bound for the function class $\hat{\mathcal{F}}^{i,j,\omega}$.
Consider each $\hat{F}^{i,j,\omega}\in \hat{\mathcal{F}}^{i,j,\omega}$.
Recall that under the Pfaffian GJ framework, we fix the input $(x,t,Z,\rho)$ to $\hat{F}^{i,j,\omega}_{(\alpha_t,\beta_t)}(x,t,Z,\rho)$ and regard it as a function of the parameter $(\alpha_t,\beta_t)$, where $(\alpha_t,\beta_t)$ is further parameterized by $(a_2,\dots,a_\degree,b_2,\dots,b_\degree)\in\R^{2\degree - 2}$ as
\begin{equation}\label{eq:ahbh}
\alpha_t=1-t+\sum_{h=2}^{\degree} a_h(t^h - t),\quad \beta_t=t+\sum_{h=2}^{\degree} b_h(t^h - t).
\end{equation}
Our goal is to construct a Pfaffian chain such that the evaluator function $\Gamma$, defined as follows for a fixed $(x,t,Z,\rho)$ and a fixed threshold $r$, as a function of $(a_2,\dots,a_\degree,b_2,\dots,b_\degree)$:
\begin{align*}
\Gamma(a_2,\dots,a_\degree,b_2,\dots,b_\degree)&\triangleq \hat{F}^{i,j,\omega}_{(\alpha_t,\beta_t)}(x,t,Z,\rho)-r,
\end{align*}
is a Pfaffian function.

Our construction of the Pfaffian chain is simple.
It consists of two functions of $(a_2,\dots,a_\degree,b_2,\dots,b_\degree)$:
\begin{align*}
f_1(a_2,\dots,a_\degree,b_2,\dots,b_\degree)&=k_i^{(\alpha',\beta',Z')}(\alpha_t,\beta_t),\\
f_2(a_2,\dots,a_\degree,b_2,\dots,b_\degree)&=k_i^{(\alpha',\beta',Z')}(\alpha_t,\beta_t)\cdot k_j^{(\alpha'',\beta'',Z'')}(\alpha_t,\beta_t).
\end{align*}
It is easy to see that with the form of $\hat{F}^{i,j,\omega}_{(\alpha_t,\beta_t)}(x,t,Z,\rho)$ in \eqref{eq:expkerfun}, the evaluator function $\Gamma$ is polynomial in $a_2,\dots,a_\degree,b_2,\dots,b_\degree$ and these two functions, and thus is a Pfaffian function with respect to this chain.

We next verify that our construction indeed results in a Pfaffian chain.
For convenience, let
\[P_i^{(\alpha',\beta',Z')}(a_2,\dots,a_\degree,b_2,\dots,b_\degree)=(\alpha_t-\alpha')^2+(\beta_t-\beta')^2+\|\alpha_tZ+\beta_tx-\alpha'Z'-\beta'\tsam_i\|^2.\]
Then
\begin{align*}
f_1(a_2,\dots,a_\degree,b_2,\dots,b_\degree)&=\exp\left(-\frac{P_i^{(\alpha',\beta',Z')}(a_2,\dots,a_\degree,b_2,\dots,b_\degree)}{2\sigma^2}\right),
\end{align*}
and
\begin{align*}
&\mspace{23mu}f_2(a_2,\dots,a_\degree,b_2,\dots,b_\degree)\\
&=\exp\left(-\frac{P_i^{(\alpha',\beta',Z')}(a_2,\dots,a_\degree,b_2,\dots,b_\degree)+P_j^{(\alpha'',\beta'',Z'')}(a_2,\dots,a_\degree,b_2,\dots,b_\degree)}{2\sigma^2}\right).
\end{align*}
We now check their partial derivatives.
We know that
\begin{align*}
\frac{\partial f_1}{\partial a_h}=-\frac{1}{2\sigma^2}\frac{\partial P_i^{(\alpha',\beta',Z')}}{\partial a_h}\cdot f_1,\quad \frac{\partial f_1}{\partial b_h}=-\frac{1}{2\sigma^2}\frac{\partial P_i^{(\alpha',\beta',Z')}}{\partial b_h}\cdot f_1,
\end{align*}
and
\begin{align*}
\frac{\partial f_2}{\partial a_h}=-\frac{1}{2\sigma^2}\biggl(\frac{\partial P_i^{(\alpha',\beta',Z')}}{\partial a_h}+\frac{\partial P_j^{(\alpha'',\beta'',Z'')}}{\partial a_h}\biggr)\cdot f_2\\
\frac{\partial f_2}{\partial b_h}=-\frac{1}{2\sigma^2}\biggl(\frac{\partial P_i^{(\alpha',\beta',Z')}}{\partial b_h}+\frac{\partial P_j^{(\alpha'',\beta'',Z'')}}{\partial b_h}\biggr)\cdot f_2.
\end{align*}
Note that 
$P_i^{(\alpha',\beta',Z')}$ is a polynomial function of $(a_2,\dots,a_\degree,b_2,\dots,b_\degree)$, and thus its partial derivatives with respect to $a_2,\dots,a_\degree,b_2,\dots,b_\degree$ are also polynomial functions.
In particular,
\begin{align*}
    \frac{\partial P_i^{(\alpha',\beta',Z')}(a_2,\dots,a_\degree,b_2,\dots,b_\degree)}{\partial a_h}&=2(t^h-t)\left(\alpha_t-\alpha'+\langle\alpha_tZ+\beta_tx-\alpha'Z'-\beta'\tsam_i,Z\rangle\right),\\
    \frac{\partial P_i^{(\alpha',\beta',Z')}(a_2,\dots,a_\degree,b_2,\dots,b_\degree)}{\partial b_h}&=2(t^h-t)\left(\beta_t-\beta'+\langle\alpha_tZ+\beta_tx-\alpha'Z'-\beta'\tsam_i,x\rangle\right).
\end{align*}
Therefore, $\frac{\partial f_1}{\partial a_h}$ and $\frac{\partial f_1}{\partial b_h}$ are polynomials in $a_2,\dots,a_\degree,b_2,\dots,b_\degree$ and $f_1$, and $\frac{\partial f_2}{\partial a_h}$ and $\frac{\partial f_2}{\partial b_h}$ are polynomials in $a_2,\dots,a_\degree,b_2,\dots,b_\degree$ and $f_2$. 
Thus, $f_1$ and $f_2$ form a Pfaffian chain.

\paragraph{Final pseudo-dimension bound.}
We now bound the pseudo-dimension of $\hat{\mathcal{F}}^{i,j,\omega}$ by applying Corollary~\ref{cor:pfaffian-gj-evaluator}.
There are $2\degree-2$ parameters $a_2,\cdots,a_\degree,b_2,\cdots,b_\degree$.
The Pfaffian chain has length $q=2$ and a Pfaffian degree of $D=2$,
and the degree of the evaluator function $\Gamma$ is~$5$. 
Therefore, by Corollary~\ref{cor:pfaffian-gj-evaluator}, for any $i,j,\omega$, we have
\[
\mathsf{Pdim}\bigl(\hat{\mathcal{F}}^{i,j,\omega}\bigr)=O(\degree^2),
\]
where the constant in $O(\degree^2)$ does not depend on $i,j,\omega$.
As a result, since $\mathsf{Pdim}\bigl(\mathcal{F}^{i,j,\omega}\bigr)\le \mathsf{Pdim}\bigl(\hat{\mathcal{F}}^{i,j,\omega}\bigr)$, we have
\[
\sup_{i\in[M],\,j\in[M],\,\omega\in([0,1]^2\times \mathbb{R}^d)^2}\mathsf{Pdim}\bigl(\mathcal{F}^{i,j,\omega}\bigr)=O(\degree^2).
\]
as desired.

\subsubsection{Pseudo-Dimension Bound for Laplacian Kernels}\label{sec:pdim-Laplacian}
In this subsection, we prove the pseudo-dimension bound for the function class $\mathcal{F}^{i,j,\omega}$ in Lemma~\ref{lem:ker-pseudo} for Laplacian kernels.
That is, we show that for any Laplacian kernel,
\[
\sup_{i\in[M],\,j\in[M],\,\omega\in([0,1]^2\times \mathbb{R}^d)^2}\mathsf{Pdim}\bigl(\mathcal{F}^{i,j,\omega}\bigr)=O(\degree^2).
\]
The proof is similar to that for the Gaussian kernels, except for a smoothness complication, which we handle through the smoothed Laplacian kernels below.

\paragraph{Smoothed Laplacian kernels.}
Recall that the Laplacian kernel is
$K((\alpha,\beta,y),(\alpha',\beta',y'))=k((\alpha,\beta,y),(\alpha',\beta',y')) B$, where
\[k((\alpha,\beta,y),(\alpha',\beta',y'))=\exp \left(-\frac{\sqrt{(\alpha-\alpha')^2+(\beta-\beta')^2+\|y-y'\|^2}}{\sigma}\right).\]
Note that this function is not differentiable with respect to $\alpha$ and $\beta$ at the point where $(\alpha-\alpha')^2+(\beta-\beta')^2+\|y-y'\|^2=0$. 
Consequently, the resulting function class we consider contains non-differentiable functions.
This makes the Pfaffian GJ framework not directly applicable, since Pfaffian functions need to be analytic.

To handle this, we consider a \emph{smoothed} Laplacian kernel with a smooth parameter $\epsilon>0$, defined as
$K^{\epsilon}((\alpha,\beta,y),(\alpha',\beta',y'))=k^{\epsilon}((\alpha,\beta,y),(\alpha',\beta',y')) B$, where
\[k^{\epsilon}((\alpha,\beta,y),(\alpha',\beta',y'))=\exp \left(-\frac{\sqrt{(\alpha-\alpha')^2+(\beta-\beta')^2+\|y-y'\|^2+\epsilon^2}}{\sigma}\right).\]
This function is differentiable with respect to $\alpha$ and $\beta$ at all points.

Under this kernel, we consider the following function class
\begin{equation}
\mathcal{F}^{i,j,\omega,\epsilon}=\left\{F_{(\alpha_t,\beta_t)}^{i,j,\epsilon}(\cdot,\cdot,\cdot,\omega)\colon \R^d\times[0,T]\times\R^d\rightarrow\R\;\middle|\;(\alpha_t,\beta_t)_{t\in[0,1]}\in\mathcal{S}_\degree \right\},
\end{equation}
where 
\begin{equation*}
\begin{split}
&\mspace{23mu}F^{i,j,\epsilon}_{(\alpha_t,\beta_t)}(x,t,Z,\omega)\\
&=
T\left(\dot\beta_t-\frac{\dot \alpha_t \beta_t}{\alpha_t}\right)^2\\
&\mspace{23mu}\cdot\Bigl( \|x\|^2
-2M\cdot k_i^{(\alpha',\beta',Z'),\epsilon}(\alpha_t,\beta_t)\cdot \langle x, BC_i^*(\alpha',\beta',Z')\rangle\\
&\mspace{50mu}+M^2\cdot k_i^{(\alpha',\beta',Z'),\epsilon}(\alpha_t,\beta_t)\cdot k_j^{(\alpha'',\beta'',Z''),\epsilon}(\alpha_t,\beta_t)\cdot \langle  BC_i^*(\alpha',\beta',Z'), BC_j^*(\alpha'',\beta'',Z'')\rangle \Bigr),
\end{split}
\end{equation*}
with
\begin{align*}
k_i^{(\alpha',\beta',Z'),\epsilon}(\alpha_t,\beta_t)&=k^{\epsilon}\bigl((\alpha_t,\beta_t,\alpha_tZ+\beta_tx),(\alpha',\beta',\alpha' Z' + \beta' \tsam_i)\bigr)\\
&=\exp \left(-\frac{\sqrt{(\alpha_t-\alpha')^2+(\beta_t-\beta')^2+\|\alpha_tZ+\beta_tx-\alpha'Z'-\beta'\tsam_i\|^2+\epsilon^2}}{\sigma}\right).
\end{align*}

We prove the following relationship between the function classes $\mathcal{F}^{i,j,\omega}$ and $\mathcal{F}^{i,j,\omega,\epsilon}$, which implies that it suffices to derive a bound on $\mathsf{Pdim}\bigl(\mathcal{F}^{i,j,\omega,\epsilon}\bigr)$ that does not depend on $\epsilon$.
\begin{lemma}\label{lem:pdim-relation-Laplacian}
Consider the function class $\mathcal{F}^{i,j,\omega}$ in \eqref{eq:integrand-classes} under the Laplacian kernel.
Then there exists an $\epsilon_0$ such that $\mathsf{Pdim}\bigl(\mathcal{F}^{i,j,\omega}\bigr)\le \mathsf{Pdim}\bigl(\mathcal{F}^{i,j,\omega,\epsilon_0}\bigr)$.
\end{lemma}

\begin{proof}
Suppose that $\mathcal{F}^{i,j,\omega}$ pseudo-shatters $m$ tuples $(x_l,t_l,Z_l)$, $l\in[m]$. 
By definition, there exist corresponding thresholds $r_1,r_2,\dots,r_m$ such that for any sign pattern $s=(s_1,s_2,\dots,s_m)\in\{0,1\}^m$, there exists a noise schedule $(\alpha_t^s,\beta_t^s)\in \mathcal{S}_\degree$ satisfying
\[
\mathsf{sign}\left(F^{i,j}_{(\alpha_t^s,\beta_t^s)}(x_l,t_l,Z_l,\omega)-r_l\right)=s_l,\quad \forall l=1,2,\dots,m,
\]
where recall that the sign function $\mathsf{sign}(a)=1$ if $a\ge 0$ and $\mathsf{sign}(a)=0$ otherwise.

Without loss of generality, we may assume that the differences
\[
F^{i,j}_{(\alpha_t^s,\beta_t^s)}(x_l,t_l,Z_l,\omega)-r_l\neq 0,
\quad \forall l\in[m],\ s\in\{0,1\}^m.
\]
To see this, consider the following fact.
Since there are a finite number of sign patterns, we can decrease each threshold $r_l$ by a sufficiently small positive amount, so that all strictly negative differences remain negative, while all nonnegative differences become strictly positive. 
Thus, all sign patterns are still realized under the new thresholds, and none of the differences is zero.

Let $\theta$ be the smallest margin between the differences $F^{i,j}_{(\alpha_t^s,\beta_t^s)}(x_l,t_l,Z_l,\omega)-r_l$ and $0$, i.e.,
\[
\theta=\min_{l\in[m],\,s\in\{0,1\}^m}\left|F_{(\alpha^s_t,\beta^s_t)}^{i,j}(x_l,t_l,Z_l,\omega)-r_l\right|.
\]
We know that for any $l\in[m]$ and $s\in\{0,1\}^m$,
\[
\lim_{\epsilon\to 0}F_{(\alpha^s_t,\beta^s_t)}^{i,j,\epsilon}(x_l,t_l,Z_l,\omega)=F_{(\alpha^s_t,\beta^s_t)}^{i,j}(x_l,t_l,Z_l,\omega).
\]
Since $[m]$ and $\{0,1\}^m$ are finite sets, the limit above implies that there exists an $\epsilon_0>0$ such that
\[
\max_{l\in[m],\,s\in\{0,1\}^m}\left|F_{(\alpha^s_t,\beta^s_t)}^{i,j,\epsilon_0}(x_l,t_l,Z_l,\omega)-F_{(\alpha^s_t,\beta^s_t)}^{i,j}(x_l,t_l,Z_l,\omega)\right|<\frac{\theta}{2}.
\]
Thus, for all $l=1,2,\dots,m$,
\begin{align*}
\mathsf{sign}\left(F^{i,j,\epsilon_0}_{(\alpha_t^s,\beta_t^s)}(x_l,t_l,Z_l,\omega)-r_l\right)
=\mathsf{sign}\left(F^{i,j}_{(\alpha_t^s,\beta_t^s)}(x_l,t_l,Z_l,\omega)-r_l\right)=s_l.
\end{align*}
Therefore, $\mathcal{F}^{i,j,\omega,\epsilon_0}$ pseudo-shatters the $m$ tuples $(x_l,t_l,Z_l),l\in[m]$, which implies that  $\mathsf{Pdim}\bigl(\mathcal{F}^{i,j,\omega}\bigr)\le \mathsf{Pdim}\bigl(\mathcal{F}^{i,j,\omega,\epsilon_0}\bigr)$.
\end{proof}

\paragraph{Bounding $\mathsf{Pdim}\bigl(\mathcal{F}^{i,j,\omega,\epsilon}\bigr)$.}
We follow the same approach as in the Gaussian kernel case.
We first construct a new function class $\hat{\mathcal{F}}^{i,j,\omega,\epsilon}$ by transforming the functions in $\mathcal{F}^{i,j,\omega,\epsilon}$, such that
$\mathsf{Pdim}\bigl(\mathcal{F}^{i,j,\omega,\epsilon}\bigr)\leq \mathsf{Pdim}\bigl(\hat{\mathcal{F}}^{i,j,\omega,\epsilon}\bigr)$.
We then apply the Pfaffian GJ framework to bound $\mathsf{Pdim}\bigl(\hat{\mathcal{F}}^{i,j,\omega,\epsilon}\bigr)$.

Similar to the Gaussian kernel case, we define
\begin{equation}\label{eq:hat-class-eps}
\begin{split}
\hat{\mathcal{F}}^{i,j,\omega,\epsilon}=\biggl\{
&\;\hat{F}^{i,j,\omega}_{(\alpha_t,\beta_t)}\colon \R^d\times[0,T]\times \R^d\times \R\to \R\\
&\biggm|\; \hat{F}^{i,j,\omega,\epsilon}_{(\alpha_t,\beta_t)}(x,t,Z,\rho)=\alpha_t^2F^{i,j,\epsilon}_{(\alpha_t,\beta_t)}(x,t,Z,\omega)-\alpha_t^2\rho,\\
&\mspace{23mu}\text{where }\ 
\alpha_t=1-t+\sum_{h=2}^{\degree} a_h(t^h - t),\;
\beta_t=t+\sum_{h=2}^{\degree} b_h(t^h - t),\;t\in[0,1],\\
&\mspace{80mu} a_h\in\R, b_h\in \R,h=2,\dots,\degree
\biggr\}.
\end{split}
\end{equation}
Following the same arguments as those in the proof of Lemma~\ref{lem:unbounded-domain}, we have that $\mathsf{Pdim}\bigl(\mathcal{F}^{i,j,\omega,\epsilon}\bigr)\le \mathsf{Pdim}\bigl(\hat{\mathcal{F}}^{i,j,\omega,\epsilon}\bigr)$.

We now apply the Pfaffian GJ framework to bound $\mathsf{Pdim}\bigl(\hat{\mathcal{F}}^{i,j,\omega,\epsilon}\bigr)$.
First, we write out each function in $\hat{\mathcal{F}}^{i,j,\omega,\epsilon}$ more explicitly as follows:
\begin{equation*}
\begin{split}
&\mspace{23mu}\hat{F}^{i,j,\omega,\epsilon}_{(\alpha_t,\beta_t)}(x,t,Z,\rho)\\
&=\alpha_t^2(F^{i,j,\epsilon}_{(\alpha_t,\beta_t)}(x,t,Z,\omega)-\rho)\\
&=
T\left(\alpha_t\dot\beta_t-\dot \alpha_t \beta_t\right)^2\\
&\mspace{23mu}\cdot\Bigl( \|x\|^2
-2M\cdot k_i^{(\alpha',\beta',Z'),\epsilon}(\alpha_t,\beta_t)\cdot \langle x, BC_i^*(\alpha',\beta',Z')\rangle\\
&\mspace{50mu}+M^2\cdot k_i^{(\alpha',\beta',Z'),\epsilon}(\alpha_t,\beta_t)\cdot k_j^{(\alpha'',\beta'',Z''),\epsilon}(\alpha_t,\beta_t)\cdot \langle  BC_i^*(\alpha',\beta',Z'), BC_j^*(\alpha'',\beta'',Z'')\rangle \Bigr)-\alpha_t^2\rho,
\end{split}
\end{equation*}
with
\begin{align*}
k_i^{(\alpha',\beta',Z'),\epsilon}(\alpha_t,\beta_t)&=k^{\epsilon}\bigl((\alpha_t,\beta_t,\alpha_tZ+\beta_tx),(\alpha',\beta',\alpha' Z' + \beta' \tsam_i)\bigr)\\
&=\exp \left(-\frac{\sqrt{(\alpha_t-\alpha')^2+(\beta_t-\beta')^2+\|\alpha_tZ+\beta_tx-\alpha'Z'-\beta'\tsam_i\|^2+\epsilon^2}}{\sigma}\right).
\end{align*}

Next, we construct a Pfaffian chain such that the evaluator function $\Gamma^{\epsilon}(a_2,\dots,a_\degree,b_2,\dots,b_\degree)\triangleq \hat{F}^{i,j,\omega,\epsilon}_{(\alpha_t,\beta_t)}(x,t,Z,\rho)-r$ is a Pfaffian function of the parameters $a_2,\dots,a_\degree,b_2,\dots,b_\degree$. 
Let
\[P_i^{(\alpha',\beta',Z')}(a_2,\dots,a_\degree,b_2,\dots,b_\degree)=(\alpha_t-\alpha')^2+(\beta_t-\beta')^2+\|\alpha_tZ+\beta_tx-\alpha'Z'-\beta'\tsam_i\|^2.\]
This is the same function as the $P_i^{(\alpha',\beta',Z')}$ for Gaussian kernels.
It is polynomial in $a_2,\dots,a_\degree,b_2,\dots,b_\degree$, and thus its partial derivatives are also polynomial in $a_2,\dots,a_\degree,b_2,\dots,b_\degree$.
Then our Pfaffian chain consists of the following four functions
\begin{align*}
&f_1(a_2,\dots,a_\degree,b_2,\dots,b_\degree)=\frac{1}{\sqrt{P_i^{(\alpha',\beta',Z')}(a_2,\dots,a_\degree,b_2,\dots,b_\degree)+\epsilon^2}},\\
&f_2(a_2,\dots,a_\degree,b_2,\dots,b_\degree)=\frac{1}{\sqrt{P_j^{(\alpha'',\beta'',Z'')}(a_2,\dots,a_\degree,b_2,\dots,b_\degree)+\epsilon^2}},\\
&f_3(a_2,\dots,a_\degree,b_2,\dots,b_\degree)=\exp{\left(-\frac{\sqrt{P_i^{(\alpha',\beta',Z')}(a_2,\dots,a_\degree,b_2,\dots,b_\degree)+\epsilon^2}}{\sigma}\right)},\\
&f_4(a_2,\dots,a_\degree,b_2,\dots,b_\degree)\\
&=\exp{\left(-\frac{\sqrt{P_i^{(\alpha',\beta',Z')}(a_2,\dots,a_\degree,b_2,\dots,b_\degree)+\epsilon^2}+\sqrt{P_j^{(\alpha'',\beta'',Z'')}(a_2,\dots,a_\degree,b_2,\dots,b_\degree)+\epsilon^2}}{\sigma}\right)}.
\end{align*}
To verify that they form a Pfaffian chain, note that
\begin{gather*}
\frac{\partial f_1}{\partial a_h}=-\frac{1}{2}\frac{\partial P_i^{(\alpha',\beta',Z')}}{\partial a_h}\cdot f_1^3,\quad \frac{\partial f_1}{\partial b_h}=-\frac{1}{2}\frac{\partial P_i^{(\alpha',\beta',Z')}}{\partial b_h}\cdot f_1^3,\\
\frac{\partial f_2}{\partial a_h}=-\frac{1}{2}\frac{\partial P_j^{(\alpha'',\beta'',Z'')}}{\partial a_h}\cdot f_2^3,\quad \frac{\partial f_2}{\partial b_h}=-\frac{1}{2}\frac{\partial P_j^{(\alpha'',\beta'',Z'')}}{\partial b_h}\cdot f_2^3,\\
\frac{\partial f_3}{\partial a_h}=-\frac{1}{2\sigma}\frac{\partial P_i^{(\alpha',\beta',Z')}}{\partial a_h} \cdot f_1\cdot f_3,\quad \frac{\partial f_3}{\partial b_h}=-\frac{1}{2\sigma}\frac{\partial P_i^{(\alpha',\beta',Z')}}{\partial b_h} \cdot f_1\cdot f_3,\\
\frac{\partial f_4}{\partial a_h}=-\frac{1}{2\sigma}\left(\frac{\partial P_i^{(\alpha',\beta',Z')}}{\partial a_h}f_1+\frac{\partial P_j^{(\alpha'',\beta'',Z'')}}{\partial a_h} f_2\right) f_4,\\
\frac{\partial f_4}{\partial b_h}=-\frac{1}{2\sigma}\left(\frac{\partial P_i^{(\alpha',\beta',Z')}}{\partial b_h}f_1+\frac{\partial P_j^{(\alpha'',\beta'',Z'')}}{\partial b_h} f_2\right) f_4.
\end{gather*}

It is easy to see that the evaluator function $\Gamma^{\epsilon}(a_2,\dots,a_\degree,b_2,\dots,b_\degree)$ is a Pfaffian function with respect to this chain since $k_i^{(\alpha',\beta',Z'),\epsilon}(\alpha_t,\beta_t)=f_3(a_2,\dots,a_\degree,b_2,\dots,b_\degree)$ and $k_i^{(\alpha',\beta',Z'),\epsilon}(\alpha_t,\beta_t)\cdot k_j^{(\alpha'',\beta'',Z''),\epsilon}(\alpha_t,\beta_t)=f_4(a_2,\dots,a_\degree,b_2,\dots,b_\degree)$.

We now bound $\mathsf{Pdim}\bigl(\hat{\mathcal{F}}^{i,j,\omega,\epsilon}\bigr)$ by applying Corollary~\ref{cor:pfaffian-gj-evaluator}.
There are $2\degree-2$ parameters $a_2,\cdots,a_\degree$, $b_2,\cdots,b_\degree$.
The Pfaffian chain has length $q=4$ and a Pfaffian degree of $D=4$,
and the degree of the evaluator function $\Gamma$ is~$5$. 
Therefore, by Corollary~\ref{cor:pfaffian-gj-evaluator}, for any $i,j,\omega,\epsilon$, we have
\[
\mathsf{Pdim}\bigl(\hat{\mathcal{F}}^{i,j,\omega,\epsilon}\bigr)=O(\degree^2),
\]
where the constant in $O(\degree^2)$ does not depend on $i,j,\omega$, or $\epsilon$.

By Lemma~\ref{lem:pdim-relation-Laplacian}, there exists an $\epsilon_0$ such that $\mathsf{Pdim}\bigl(\mathcal{F}^{i,j,\omega}\bigr)\le \mathsf{Pdim}\bigl(\mathcal{F}^{i,j,\omega,\epsilon_0}\bigr)$.
Combining this with $\mathsf{Pdim}\bigl(\mathcal{F}^{i,j,\omega,\epsilon_0}\bigr)\le \mathsf{Pdim}\bigl(\hat{\mathcal{F}}^{i,j,\omega,\epsilon_0}\bigr)$, and the fact that the bound $\mathsf{Pdim}\bigl(\hat{\mathcal{F}}^{i,j,\omega,\epsilon}\bigr)=O(\degree^2)$ does not depend on $\epsilon$, we have
\[
\sup_{i\in[M],\,j\in[M],\,\omega\in([0,1]^2\times \mathbb{R}^d)^2}\mathsf{Pdim}\bigl(\mathcal{F}^{i,j,\omega}\bigr)=O(\degree^2).
\]
as desired.

\section{AI Disclosure}\label{sec:aidis}

The problem formulation was proposed by the authors without involving AI.
The authors first collaborated with GPT-5.4 Pro to derive results for a special setting of the problem, and then used the results as a stepping stone to further discuss with GPT-6 Pro and obtain the proofs in the paper. The authors have also iterated with GPT to refine the proofs. The authors take full responsibility for the correctness of the results.

\bibliographystyle{abbrv}
\bibliography{references}

\appendix

\section{Additional Material for \Cref{sec:main-results}}\label{app:main-result}

\subsection{Proof of Corollary~\ref{coro:explicit-loss}}\label{app:form}
\begin{proof}[Proof of Corollary~\ref{coro:explicit-loss}]
We use the shorthand
\begin{gather*}
K_i(\alpha',\beta',Z')=K\bigl((\alpha_t,\beta_t,\alpha_tZ+\beta_tx),(\alpha',\beta',\alpha' Z' + \beta' \tsam_i)\bigr)
\end{gather*}
for clarity. Then, by plugging \eqref{eq:scoreform} into \eqref{eq:loss-noise-opt}, we get
\begin{align*}
    \loss_{(\alpha_t,\beta_t)}(x)&=\int_0^T \left(\dot \beta_t-\frac{\dot \alpha_t\beta_t}{\alpha_t}\right)^2 \E[Z\sim N(0,I_d)]{\left\|\sum_{i=1}^M \E[\substack{(\alpha',\beta')\sim\mu\\ Z'\sim N(0,I_d)}]{K_i(\alpha',\beta',Z')
{C_i^*(\alpha',\beta',Z')}} \  -\ x\ \right\|^2}dt\\
&=\sum_{i,j\in[M]} \mathbb{E}_{\substack{(\alpha',\beta'),(\alpha'',\beta'')\sim\mu\\ Z',Z''\sim N(0,I_d)}}\Biggl[\int_0^T \mathbb{E}_{Z}\Biggl[\left(\dot \beta_t-\frac{\dot \alpha_t\beta_t}{\alpha_t}\right)^2 \Biggl[\frac{\|x\|^2}{M^2}-2\frac{\langle K_i(\alpha',\beta',Z')C_i^*(\alpha',\beta',Z'),x \rangle}{M}\\
&\qquad \qquad\qquad\qquad\qquad +\langle K_i(\alpha',\beta',Z')C_i^*(\alpha',\beta',Z'),K_j(\alpha'',\beta'',Z'')C_j^*(\alpha'',\beta'',Z'')\rangle\Biggr]\Biggr]dt\Biggr]\\
&=\frac{1}{M^2}\sum_{i,j\in[M]} \mathbb{E}_{\omega}\Biggl[\int_0^T \mathbb{E}_{Z}\Biggl[\left(\dot \beta_t-\frac{\dot \alpha_t\beta_t}{\alpha_t}\right)^2 \Biggl[\|x\|^2-2M\langle K_i(\alpha',\beta',Z')C_i^*(\alpha',\beta',Z'),x\rangle\\
& \qquad \qquad\qquad\qquad\qquad +M^2\langle K_i(\alpha',\beta',Z')C_i^*(\alpha',\beta',Z'),K_j(\alpha'',\beta'',Z'')C_j^*(\alpha'',\beta'',Z'')\rangle\Biggr]\Biggr]dt\Biggr],
\end{align*}
where $\omega=(\alpha',\beta',Z',\alpha'',\beta'',Z'')$ and both $(\alpha',\beta',Z')$ and $(\alpha'',\beta'',Z'')$ are independent draws from  $ \mu\otimes  N(0,I_d)$.
Subsequently, by setting
\begin{equation*}
\begin{split}
    &\mspace{23mu}F^{i,j}_{(\alpha_t,\beta_t)}(x,t,Z,\omega)\\
    &=
    T\left(\dot\beta_t-\frac{\dot \alpha_t \beta_t}{\alpha_t}\right)^2\Bigl( \|x\|^2
    -2M\langle x, K_i(\alpha',\beta',Z')C_i^*(\alpha',\beta',Z')\rangle\\
    &\mspace{165mu}+M^2\langle K_i(\alpha',\beta',Z') C_i^*(\alpha',\beta',Z'),K_j(\alpha'',\beta'',Z'') C_j^*(\alpha'',\beta'',Z'')\rangle \Bigr),
\end{split}
\end{equation*}
we get
\begin{align*}
\loss_{(\alpha_t,\beta_t)}(x)=\frac{1}{M^2}\sum_{i,j\in[M]}\E[\omega]{\frac{1}{T}\int_0^T \E[Z\sim  N(0,I_d)]{F^{i,j}_{(\alpha_t,\beta_t)}(x,t,Z,\omega)}dt},\quad \forall x\in\R^d.
\end{align*}

\end{proof}

\section{Additional Material for \Cref{sec:proof-representer-d-1}}
\subsection{Proof of Lemma~\ref{lem:observation-operator-d}}
\label{sec:proof-lem-observation-operator}

\begin{proof}
Recall that the operator $T_i:\HH\to L^2(\mu\otimes N(0,I_d);\R^d)$, $i=1,2,\dots,M$, is
defined by
\begin{equation*}
(T_i f)(\alpha,\beta,z)
=f\bigl(\alpha,\beta,\alpha z+\beta X_i\bigr),
\qquad \forall f\in\HH.
\end{equation*}
We first prove that this is well-defined. Since we assume that the kernel $K$
is continuous, one can verify that every $f\in\HH$ is continuous, and thus
$f(\alpha,\beta,\alpha Z+\beta X_i)$, with
$(\alpha,\beta,Z)\sim\mu\otimes N(0,I_d)$, is a well-defined random variable.
We also need to prove that $T_i f\in L^2(\mu\otimes N(0,I_d);\R^d)$ for all
$f\in\HH$. To see this, note that

\begin{align}
    \|f(\alpha,\beta,y)\|^2&=\left\langle f(\cdot),K\big(\cdot,(\alpha,\beta,y)\big)f(\alpha,\beta,y)\right\rangle_{\HH}\nonumber\\
    &\leq \|f\|_{\HH}\|K\big(\cdot,(\alpha,\beta,y)\big)f(\alpha,\beta,y)\|_{\HH}\nonumber\\
    &=\|f\|_{\HH}\sqrt{\left\langle f(\alpha,\beta,y),K\big((\alpha,\beta,y),(\alpha,\beta,y)\big)f(\alpha,\beta,y)\right\rangle},\label{eq:repr-d-dim}\\
    &\leq\|f\|_{\HH} \left\|K\big((\alpha,\beta,y),(\alpha,\beta,y)\big) \right\|_{2}^{1/2}\|f(\alpha,\beta,y)\|\nonumber,
\end{align}
where \eqref{eq:repr-d-dim} follows from the reproducing property. Thus, we get
\begin{align*}
    \|f(\alpha,\beta,y)\| &\leq \|f\|_{\HH} \left\|K\big((\alpha,\beta,y),(\alpha,\beta,y)\big) \right\|_2^{1/2},
\end{align*}
which means
\begin{align*}
    \|f(\alpha,\beta,y)\|^2 &\leq \|f\|_{\HH}^2 \left\|K\big((\alpha,\beta,y),(\alpha,\beta,y)\big) \right\|_2.
\end{align*}
Subsequently,
\begin{align}
&\mspace{23mu}\E[\substack{(\alpha,\beta)\sim\mu\\ Z\sim N(0,I_d)}]
{\bigl\|(T_if)(\alpha,\beta,Z)\bigr\|^2}\nonumber\\
&=\E[\substack{(\alpha,\beta)\sim\mu\\ Z\sim N(0,I_d)}]
{\bigl\|f(\alpha,\beta,\alpha Z+\beta X_i)\bigr\|^2}
\nonumber\\
&\leq
\lVert f\rVert_{\HH}^{2}
\E[\substack{(\alpha,\beta)\sim\mu\\ Z\sim N(0,I_d)}]
{\Big\|
K\bigl((\alpha,\beta,\alpha Z+\beta X_i),(\alpha,\beta,\alpha Z+\beta X_i)\bigr)\Big\|_{2}
},\nonumber
\end{align}
By our assumption on the kernel function $K$, we know that
\begin{equation*}
\E[\substack{(\alpha,\beta)\sim\mu\\ Z\sim N(0,I_d)}]
{
\Big\|K\bigl((\alpha,\beta,\alpha Z+\beta X_i),(\alpha,\beta,\alpha Z+\beta X_i)\bigr)\Big\|_{2}
}
<\infty.
\end{equation*}
Thus, the operator $T_i$ is
well-defined and bounded.

By the Riesz representation theorem, the adjoint operator of $T_i$ is the
unique linear and bounded operator
$T_i^*:L^2(\mu\otimes N(0,I_d);\R^d)\to\HH$ such that
\begin{equation*}
\langle T_i f,C\rangle_{L^2}
=\langle f,T_i^*C\rangle_{\HH},
\qquad
\forall f\in\HH,\quad
\forall C\in L^2(\mu\otimes N(0,I_d);\R^d).
\end{equation*}
We now prove that, for all $C\in L^2(\mu\otimes N(0,I_d);\R^d)$,
$T_i^*$ satisfies
\begin{equation*}
\begin{aligned}
(T_i^*C)(\alpha,\beta,y)
={}&
\E[\substack{(\alpha',\beta')\sim\mu\\ Z'\sim N(0,I_d)}]
{
K\Bigl(
(\alpha,\beta,y),
(\alpha',\beta',\alpha'Z'+\beta'X_i)
\Bigr)C(\alpha',\beta',Z')}.
\end{aligned}
\end{equation*}

We first verify that this expectation is finite. Note that, for any
$(\alpha,\beta,y)\in[0,1]^2\times\R^d$, and $v\in \R^d$, the function $ K\bigl(\cdot,(\alpha,\beta,y)\bigr)v$ is in $\HH$.
Thus, for any $(\alpha',\beta',Z')\in[0,1]^2\times\R^d$,
\begin{equation*}
T_i\bigl(K(\cdot,(\alpha,\beta,y))v\bigr)(\alpha',\beta',Z')
=
K\Bigl(
(\alpha,\beta,y), (\alpha',\beta',\alpha'Z'+\beta'X_i)
\Bigr)v.
\end{equation*}
We have established the well-definedness of $T_i$, which implies that
$T_i\bigl(K(\cdot,(\alpha,\beta,y))v\bigr)\in L^2(\mu\otimes N(0,I_d);\R^d)$. Therefore,
\begin{align*}
\E[\substack{(\alpha',\beta')\sim\mu\\ Z'\sim N(0,I_d)}]
{\Big\langle C(\alpha',\beta',Z')
,K\Bigl(
(\alpha,\beta,y),
(\alpha',\beta',\alpha'Z'+\beta'X_i)
\Bigr)v\Big\rangle}
&=\bigl\langle C,T_i\bigl(K(\cdot,(\alpha,\beta,y))v\bigr)\bigr\rangle_{L^2}\\
&\leq \|C\|_{L^2}
\,
\bigl\|T_i(K(\cdot,(\alpha,\beta,y))v)\bigr\|_{L^2}\\
&<\infty.
\end{align*}

We now prove the form of $T_i^*C$. Note that, by the reproducing property,
\begin{equation*}
\langle(T_i^*C)(\alpha,\beta,y),v\rangle
=
\Bigl\langle
T_i^*C,
K\bigl(\cdot,(\alpha,\beta,y)\bigr)v
\Bigr\rangle_{\HH}.
\end{equation*}
Then, by the definition of $T_i^*$,
\begin{align*}
\Bigl\langle
T_i^*C,
K\bigl(\cdot ,(\alpha,\beta,y)\bigr)v
\Bigr\rangle_{\HH}
&=
\bigl\langle C,T_i\bigl(K(\cdot,(\alpha,\beta,y))v\bigr)\bigr\rangle_{L^2}
\\
&=
\E[\substack{(\alpha',\beta')\sim\mu\\ Z'\sim N(0,I_d)}]
{\Big\langle C(\alpha',\beta',Z')
,K\Bigl(
(\alpha',\beta',\alpha'Z'+\beta'X_i),(\alpha,\beta,y)
\Bigr)v\Big\rangle}.
\end{align*}
As $K$ is real-valued and symmetric, we have
\begin{equation*}
    K((\alpha,\beta,y),(\alpha',\beta',y'))=K((\alpha',\beta',y'),(\alpha,\beta,y))^*,
\end{equation*}
and thus,
\begin{equation}
    \Big\langle C(\alpha',\beta',Z')
,K\Bigl(
(\alpha',\beta',\alpha'Z'+\beta'X_i),(\alpha,\beta,y)
\Bigr)v\Big\rangle=\Big\langle K\Bigl((\alpha,\beta,y),
(\alpha',\beta',\alpha'Z'+\beta'X_i)
\Bigr)C(\alpha',\beta',Z')
,v\Big\rangle.\nonumber
\end{equation}
This gives us
\begin{align}
    \langle(T_i^*C)(\alpha,\beta,y),v\rangle&=\E[\substack{(\alpha',\beta')\sim\mu\\ Z'\sim N(0,I_d)}]
{\Big\langle K\Bigl((\alpha,\beta,y),
(\alpha',\beta',\alpha'Z'+\beta'X_i)
\Bigr)C(\alpha',\beta',Z')
,v\Big\rangle},\quad \forall v\in\R^d\nonumber\\
&=\Big\langle\E[\substack{(\alpha',\beta')\sim\mu\\ Z'\sim N(0,I_d)}]{K\Bigl((\alpha,\beta,y),
(\alpha',\beta',\alpha'Z'+\beta'X_i)
\Bigr)C(\alpha',\beta',Z')},v\Big\rangle,\quad \forall v\in\R^d.\nonumber
\end{align}
As this is true for all $v\in \R^d$, we get 
\begin{equation}
    (T_i^*C)(\alpha,\beta,y)=\E[\substack{(\alpha',\beta')\sim\mu\\ Z'\sim N(0,I_d)}]{K\Bigl((\alpha,\beta,y),
(\alpha',\beta',\alpha'Z'+\beta'X_i)
\Bigr)C(\alpha',\beta',Z')},\nonumber
\end{equation}
which completes the proof.

\end{proof}
\section{Additional Material for \Cref{sec:sample-compl}}
\label{app:sample-compl}

\begin{lemma}\label{lem:covnumexbound}
    Let $\mathcal{F}$ be a nonempty set of real functions mapping from a domain $\mathcal{X}$ into the real interval $[-H,H]$, and suppose $\mathcal{F}$ has a finite
pseudo-dimension $\Delta$. 
Consider the $L_2(Q)$ distance below with respect to a probability measure $Q$:
\[
\|g-h\|_{L_2(Q)}=\left(\E[X\sim Q]{(g(X)-h(X))^2}\right)^{1/2},\qquad g,h\in \mathcal{F}.
\]
Then,
\[
N(Hu,\mathcal{F},L_2(Q))\leq 2\left[ \frac{8e}{u^2}\log\frac{32e}{u^2} \right]^{\Delta},\qquad 0<u\leq 2.
\]
\end{lemma}
\begin{proof}
    By \cite[Theorem 18.5]{ABnnl}, we have that for function classes $\mathcal{F}'$ mapping to the real interval $[0,1]$, with pseudo-dimension $\Delta$, the packing number is
    \[
    M(\epsilon,\mathcal{F}',L_1(Q))\leq 2\left[ \frac{2e}{\epsilon}\log\frac{8e}{\epsilon} \right]^{\Delta},\qquad 0<\epsilon\leq 1.
    \]
    We will transform $N(Hu,\mathcal{F},L_2(Q))$ (which is the quantity we want) in a way so that we use this packing number bound. First, we convert it to the $L_1$ norm, then take into account the scaling, and finally relate it with packing numbers.

    Let $g,h\in\mathcal{F}'$. As $g(\cdot),h(\cdot)\in[0,1]$, we have that $|g(\cdot)-h(\cdot)|^2\leq |g(\cdot)-h(\cdot)|$. Thus, by integrating over $\mathcal{X}$ with respect to measure $Q$, we get
    \[
    \|g-h\|^2_{L_2(Q)}\leq \|g-h\|_{L_1(Q)}.
    \]
    This implies that for $\epsilon\in(0,1]$, if $\|g-h\|_{L_1(Q)}\le \epsilon^2$, then $\|g-h\|_{L_2(Q)}\le \epsilon$. Thus,
    \[
    N(\epsilon,\mathcal{F}',L_2(Q))\leq N(\epsilon^2,\mathcal{F}',L_1(Q)),\qquad 0<\epsilon\leq 1.
    \]
    Let $\mathcal{F}$ be the class of rescaled functions from $\mathcal{F}'$: $\mathcal{F}=\{f:\mathcal{X}\rightarrow [-H,H]\ |\ f=2Hf'-H, f'\in\mathcal{F}'\}$. Radius $Hu$ for class $\mathcal{F}$ corresponds to radius $u/2$ for class $\mathcal{F}'$. Subsequently,
    \[
    N(Hu,\mathcal{F},L_2(Q))\leq N(u/2,\mathcal{F}',L_2(Q)).
    \]
    Finally,
    \begin{align*}
        N(Hu,\mathcal{F},L_2(Q))&\leq N(u/2,\mathcal{F}',L_2(Q))\\
        &\leq N(u^2/4,\mathcal{F}',L_1(Q))\\
        &\leq M(u^2/4,\mathcal{F}',L_1(Q)),
    \end{align*}
    where the last inequality follows by taking a maximal packing. 
    Note that the pseudo-dimension of the function class $\mathcal{F}$ is equal to the pseudo-dimension of $\mathcal{F}'$, which is $\Delta$.
    Then plugging in the bound for the packing number, we get the lemma.
\end{proof}

\begin{corollary}\label{cor:dudleyfromwain}
Consider the empirical Rademacher complexity of a function class $\mathcal{F}$ on $n$ data samples $x_1,x_2,\dots,x_n$, i.e.,
    \[
    \widehat{\mathfrak{R}}(\mathcal{F};x_1,\cdots,x_n)=\E{\sup_{f\in\mathcal{F}}\frac{1}{n}\sum_{i=1}^n\epsilon_if(x_i)},
    \]
    where $\epsilon_1,\dots,\epsilon_n$ are i.i.d.\ random variables independent of everything else with $\P{\epsilon_l=1}=1/2$ and $\P{\epsilon_l=-1}=1/2$.
    Assume that the range of every function $f\in\mathcal{F}$ is contained in the interval $[-H,H]$. Consider the empirical distance $d_n(f,g)=\bigl( \frac{1}{n}\sum_{i=1}^n \left(f(x_i)-g(x_i)\right)^2\bigr)^{1/2}$, and let $N(r,\mathcal{F},d_n)$ denote the covering number of $\mathcal{F}$ for radius $r$ and pseudometric $d_n$. Then,
    \[
    \widehat{\mathfrak{R}}(\mathcal{F};x_1,\cdots,x_n)\le 32\int_0^{2H}\sqrt{\frac{\log N(r,\mathcal{F},d_n)}{n}}dr.
    \]
\end{corollary}
\begin{proof}
This is a corollary of Theorem~5.22 in \cite{Wainwright_2019}, which we paraphrase below.
Let $\{Y_{\theta},\theta\in \mathbb{T}\}$ be a zero-mean sub-Gaussian process with respect to a pseudometric $\rho$, i.e.,
\[
\E{e^{\lambda (Y_{\theta}-Y_{\widetilde{\theta}})}}\le e^{\frac{\lambda^2\rho^2(\theta,\widetilde{\theta})}{2}},\quad \text{for all }\theta,\widetilde{\theta}\in\mathbb{T}, \lambda\in\R.
\]
Then for any $\delta\in[0,D]$, where $D=\sup_{\theta,\widetilde{\theta}\in\mathbb{T}}\rho(\theta,\widetilde{\theta})$, we have
\[
\E{\sup_{\theta,\widetilde{\theta}\in\mathbb{T}}(Y_{\theta}-Y_{\widetilde{\theta}})}\le 
2\E{\sup_{\substack{\gamma,\gamma'\in\mathbb{T}\\ \rho(\gamma,\gamma')\le \delta}}(Y_{\gamma}-Y_{\gamma'})}
+32\int_0^D\sqrt{\log N(u,\mathbb{T},\rho)}du.
\]

For our setting, for each $f\in\mathcal{F}$, let 
\[Y_f=\frac{1}{n}\sum_{i=1}^n\epsilon_i f(x_i),\]
where $\epsilon_1,\dots,\epsilon_n$ are i.i.d.\ random variables independent of everything else with $\P{\epsilon_l=1}=\P{\epsilon_l=-1}=1/2$.
We first verify that $\{Y_f,f\in\mathcal{F}\}$ is a zero-mean sub-Gaussian process with respect to pseudometric $\rho = \frac{1}{\sqrt{n}}d_n$.
It is easy to see that $\E{Y_f}=0$.
Now for any $\lambda>0$, we have that
    \begin{align}
        \E{e^{\lambda(Y_f-Y_g)}}&=\E[]{e^{\lambda\cdot\frac{1}{n}\sum_{i=1}^n\epsilon_i(f(x_i)-g(x_i))}}\nonumber\\
        &=\prod_{i=1}^n\E{e^{\frac{\lambda}{n}\epsilon_i(f(x_i)-g(x_i))}}\nonumber\\
        &=\prod_{i=1}^n{\frac{1}{2}\left(e^{\frac{\lambda}{n}(f(x_i)-g(x_i))}+e^{-\frac{\lambda}{n}(f(x_i)-g(x_i))}\right)}\nonumber\\
        &\le \prod_{i=1}^n{e^{\frac{\lambda^2}{2n^2}(f(x_i)-g(x_i))^2}}\nonumber\\
        &={e^{\frac{\lambda^2}{2n^2}\sum_{i=1}^n(f(x_i)-g(x_i))^2}}\nonumber\\
        &=e^{\frac{\lambda^2d_n^2(f,g)}{2n}},\nonumber
    \end{align}
    where we have used the fact that $\frac{1}{2}e^a+\frac{1}{2}e^{-a}\le e^{\frac{1}{2}a^2}$ for all $a\in\R$.
    This completes the verification.

    We now bound the empirical Rademacher complexity using $\E{\sup_{f,g\in\mathcal{F}}(Y_f-Y_g)}$ so we can apply Theorem~5.22 in \cite{Wainwright_2019}.
    In particular, fixing any $g\in\mathcal{F}$, we get
    \[
    \widehat{\mathfrak{R}}(\mathcal{F};x_1,\cdots,x_n)=\E[]{\sup_{f\in\mathcal{F}}Y_f}
    =\E[]{\sup_{f\in\mathcal{F}}(Y_f-Y_g)+Y_g}=\E[]{\sup_{f\in\mathcal{F}}(Y_f-Y_g)},
    \]
    where we have used the zero-mean property $\E{Y_g}=0$.
    As this is true for all $g\in\mathcal{F}$, it follows that
    \[
    \widehat{\mathfrak{R}}(\mathcal{F};x_1,\cdots,x_n)\le\E[]{\sup_{f,g\in\mathcal{F}}(Y_f-Y_g)}.
    \]
Applying Theorem~5.22 with the pseudometric $\rho = \frac{1}{\sqrt{n}}d_n$ and letting $\delta\to 0$ yield the desired bound.
\end{proof}

\end{document}